\documentclass[preprint,review,10pt,a4paper]{elsarticle}[2026/01/09]

\usepackage{amsmath}
\usepackage{amssymb}
\usepackage{amsthm}
\usepackage{mathrsfs}

\usepackage{booktabs}
\usepackage{multirow}
\usepackage[table]{xcolor}
\usepackage{pifont}
\usepackage{float}

\usepackage{enumitem}
\usepackage{algorithm}
\usepackage{algpseudocode}

\usepackage{array}
\usepackage{tabularx}
\newcommand{\cmark}{\textcolor{green!55!black}{\ding{51}}}
\newcommand{\xmark}{\textcolor{red!75!black}{\ding{55}}}

\definecolor{bestcolor}{HTML}{F4CCCC}
\definecolor{secondcolor}{HTML}{FCE5CD}
\definecolor{thirdcolor}{HTML}{FFF2CC}

\usepackage[most]{tcolorbox}
\definecolor{suppbg}{RGB}{245,247,249}
\definecolor{suppborder}{RGB}{225,229,234}

\biboptions{numbers,sort&compress}

\usepackage{url}
\usepackage[hidelinks]{hyperref}

\usepackage{tgtermes}
\usepackage{geometry}
\usepackage{setspace}
\usepackage{caption}
\usepackage{rotating}
\usepackage{etoolbox}
\makeatletter
\patchcmd{\pprintMaketitle}{\Large\@title}{\fontsize{14}{17}\selectfont\@title}{}{\typeout{PR: title patch failed}}
\patchcmd{\pprintMaketitle}{\normalsize\elsauthors}{\footnotesize\elsauthors}{}{\typeout{PR: authors patch failed}}
\AtBeginDocument{\doublespacing\pagestyle{plain}\let\ps@pprintTitle\ps@plain}
\AfterEndEnvironment{frontmatter}{\typeout{PR: body \f@size, \the\baselineskip, \the\textwidth, \the\textheight}}
\makeatother

\newcolumntype{Y}[1]{>{\raggedright\arraybackslash}m{#1}}
\newcommand{\PRtablefont}{%
  \let\small\normalsize\let\scriptsize\normalsize
  }
\newcommand{\PRtabular}[1]{%
  \ifstrequal{#1}{cllcccc}{\PRtab{cY{85pt}Y{83pt}cccc}}{%
  \ifstrequal{#1}{cllccccc}{\PRtab{cY{77pt}Y{45pt}Y{33pt}cccc}}{%
  \ifstrequal{#1}{lcc}{\setlength{\tabcolsep}{8pt}}{}%
  \ifstrequal{#1}{lccccc}{\setlength{\tabcolsep}{5pt}}{}%
  \ifstrequal{#1}{@{}ccccccccc@{}}{\setlength{\tabcolsep}{1.6pt}}{}%
  \PRtab{#1}}}}
\newcommand{\PRnaturalwidth}[3]{%
  \setlength{\tabcolsep}{2pt}%
  \ifdim\linewidth>400pt
    \setlength{\tabcolsep}{2.3pt}\renewcommand{\arraystretch}{0.95}%
    \setlength{\aboverulesep}{1pt}\setlength{\belowrulesep}{1pt}%
  \else
    \let\PRtab\tabular\let\tabular\PRtabular
  \fi
  \sbox0{\ignorespaces#3\unskip}%
  \typeout{PR: table \thetable\space width=\the\wd0, limit=\the\linewidth}%
  \usebox0}
\AtBeginEnvironment{table}{\PRtablefont}
\AtBeginEnvironment{sidewaystable}{\PRtablefont}
\ExplSyntaxOn
\RenewDocumentEnvironment{table*}{O{tp} +b}{
  \exp_args:Nee \tl_if_in:nnTF {\tl_to_str:n{#2}} {\tl_to_str:n{\multicolumn}}
    {\begin{sidewaystable}[p]#2\end{sidewaystable}}
    {\begin{table}[#1]#2\end{table}}
}{}
\ExplSyntaxOff
\setdisplayskipstretch{1}
\appto\normalsize{%
 \setlength{\abovedisplayskip}{4pt plus 1pt minus 1pt}%
 \setlength{\belowdisplayskip}{4pt plus 1pt minus 1pt}%
 \setlength{\abovedisplayshortskip}{2pt}%
 \setlength{\belowdisplayshortskip}{3pt}}
\setlist[itemize]{nosep}
\journal{Pattern Recognition}

\begin{document}

% =========================================================
% Title, authors, abstract, and keywords
% =========================================================
\begin{frontmatter}

\title{Context Before Aggregation: Spatially Aligned Conditioning for Ultra-High-Resolution Object Detection}

% Fill in author information when preparing the appropriate version.
% Use Elsevier author commands, not ICLR's \And or \AND.
%
% \author[aff1]{Author Name}
% \affiliation[aff1]{
%     organization={Department, University},
%     city={City},
%     country={Country}
% }

% =========================================================
% Authors
% =========================================================

\author[1]{\textcolor{black}{Changbai} Li}
\ead{changboli@buaa.edu.cn}

\author[2]{\textcolor{black}{Sirui} Li}

\author[3]{\textcolor{black}{Wenjie} Cong}

\author[4]{\textcolor{black}{Yizhen} Wang}

\author[1]{\textcolor{black}{Linruo} Wang}

\author[3]{\textcolor{black}{Yating} Ren}

\author[5]{\textcolor{black}{Shuwei} Shao}

\author[6]{\textcolor{black}{Linlin} Yang}

\author[7]{\textcolor{black}{Hanlin} Chen}

\author[8]{\textcolor{black}{Baochang} Zhang}

\author[1,3]{\textcolor{black}{Huobin} Tan%
\texorpdfstring{\corref{cor1}}{}}

\ead{thbin@buaa.edu.cn}

\cortext[cor1]{Corresponding author}

% =========================================================
% Affiliations
% =========================================================

\affiliation[1]{
    organization={Hangzhou International Innovation Institute},
    addressline={Beihang University},
    city={Hangzhou},
    postcode={310020},
    country={China}
}

\affiliation[2]{
    organization={College of Computer Science and Cyber Security},
    addressline={Chengdu University of Technology},
    city={Yibin},
    postcode={644000},
    country={China}
}

\affiliation[3]{
    organization={School of Software},
    addressline={Beihang University},
    city={Beijing},
    postcode={100191},
    country={China}
}

\affiliation[4]{
    organization={The School of Artificial Intelligence},
    addressline={Shanghai Jiao Tong University},
    city={Shanghai},
    postcode={200240},
    country={China}
}

\affiliation[5]{
    organization={School of Mechanical and Aerospace Engineering},
    addressline={Nanyang Technological University},
    city={Singapore},
    postcode={639798},
    country={Singapore}
}

\affiliation[6]{
    organization={The State Key Laboratory of Media Convergence
    and Communication},
    addressline={Communication University of China},
    city={Beijing},
    postcode={100024},
    country={China}
}

\affiliation[7]{
    organization={School of Computing},
    addressline={National University of Singapore},
    city={Singapore},
    postcode={117417},
    country={Singapore}
}

\affiliation[8]{
    organization={The School of Artificial Intelligence},
    addressline={Beihang University},
    city={Beijing},
    postcode={100191},
    country={China}
}

\begin{abstract}
Sparse global--local detectors improve the efficiency of
ultra-high-resolution (UHR) object detection by allocating
high-resolution computation to a limited number of informative
regions. However, global observations are primarily used for
region selection and downstream decoding, leaving local
features to be constructed without spatially corresponding
scene context before multi-scale aggregation.
We refer to this limitation as the pre-aggregation
representation bottleneck.
To address this bottleneck, we propose SAC-UHR, a simple
and effective framework that incorporates spatially aligned
scene context into local feature construction before
multi-scale aggregation.
Specifically, SAC-UHR maps global features to the coordinate
system of each selected patch and decomposes local features
into a smoothed structural representation and a local
reconstruction residual.
An asymmetric semantic--detail interaction mechanism
conditions the structural representation on aligned global
context while independently refining fine-grained details
using local information alone.
The resulting features are subsequently aggregated for
query-based global--local detection.
Experiments on SODA-A and STAR demonstrate that SAC-UHR
improves $\mathrm{AP}_{50}$ over the sparse global--local
baseline by 3.7 and 1.9 percentage points, respectively,
while maintaining competitive inference efficiency.
Ablation studies further support the effectiveness of
pre-aggregation conditioning and asymmetric interaction
between structure and detail.
Additional experiments with Cascade R-CNN equipped with
HS-FPN demonstrate the applicability of the proposed
conditioning mechanism to a two-stage detection architecture
under both exhaustive sliding-window detection and sparse
patch selection.
\end{abstract}


\end{frontmatter}

% =========================================================
% Main text
% =========================================================
\begin{figure*}[!h]
\centering
\includegraphics[width=1.0\textwidth]{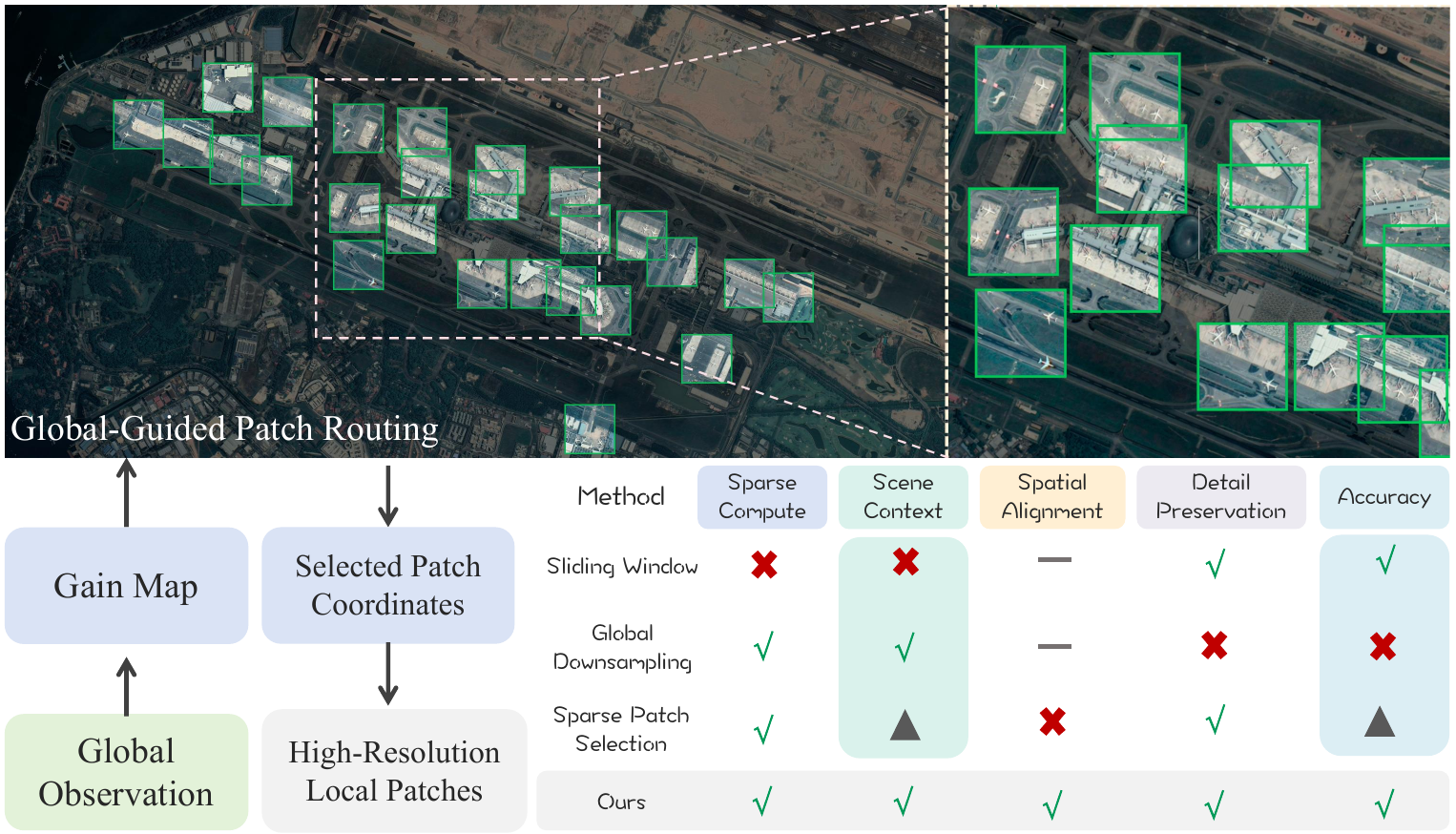}
\caption{
Motivation and overview of SAC-UHR.
The upper panel shows inherited global-guided routing for selecting
high-resolution local patches. The lower panel compares representative UHR
detection paradigms, highlighting that SAC-UHR combines sparse
computation, spatially aligned scene context, and local-detail refinement.
Symbols denote supported, absent, partial, or inapplicable properties.
}
\label{fig:head}
\end{figure*}

\begin{figure*}[t]
    \centering
    \includegraphics[width=1.0\textwidth]{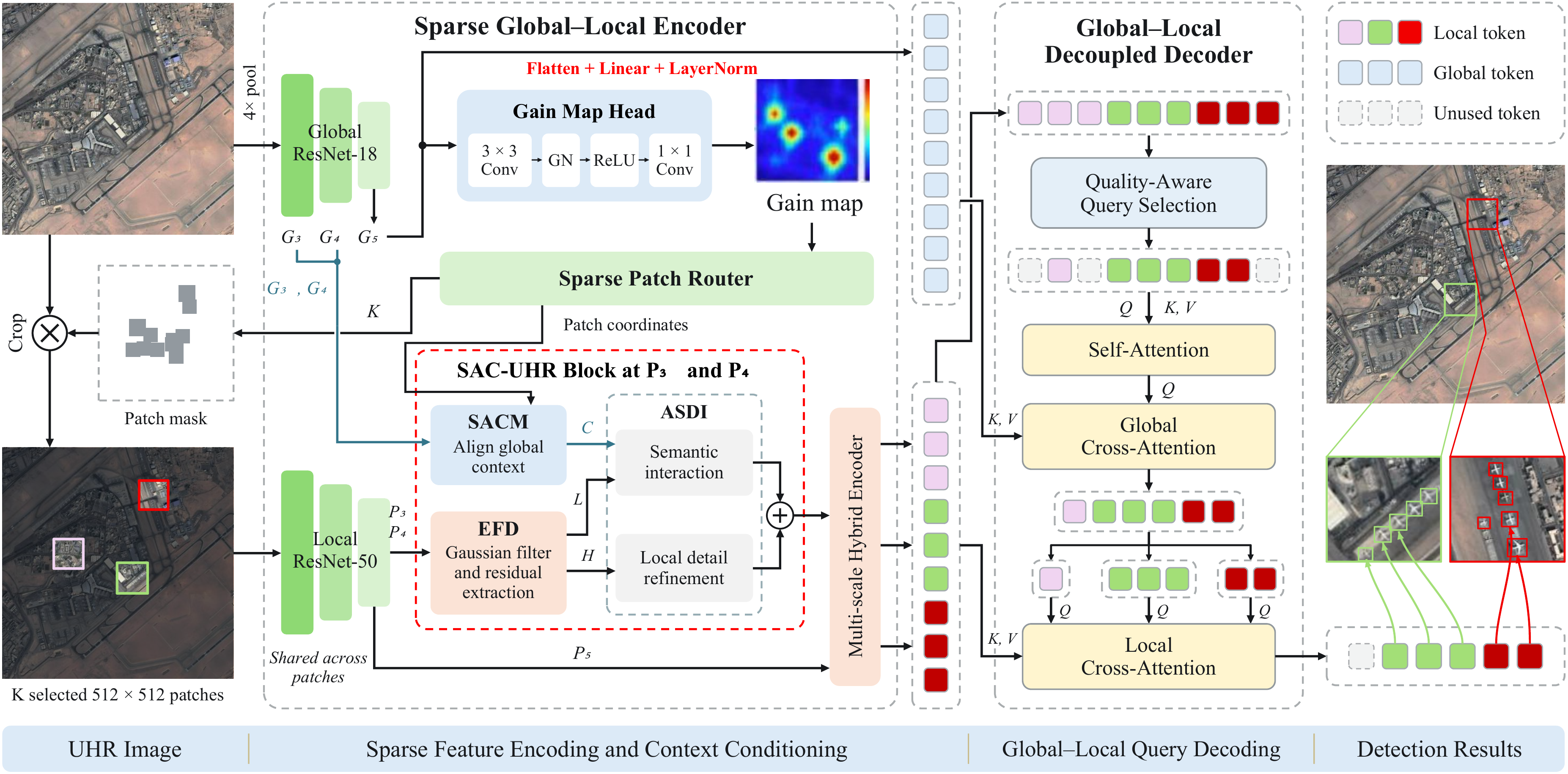}
    \caption{
    Overall architecture of SAC-UHR.
    The global backbone guides sparse patch selection and
    provides scene context for local feature enhancement.
    Before multi-scale aggregation, the SAC-UHR block
    (red dashed box) integrates SACM, EFD, and ASDI at
    $P_3$ and $P_4$ to condition structural features on
    aligned global context while refining local details
    independently. The global--local decoder subsequently
    produces full-image detections. Different token colors
    indicate different image patches.
    }
    \label{fig:sac_uhr_pipeline}
\end{figure*}

\section{Introduction}
\label{sec:introduction}

Ultra-high-resolution (UHR) remote sensing images can capture both
the layout of a large scene and individual objects that occupy only
a small fraction of the image~\citep{DOTA,cheng2022towards,star}.
Retaining the spatial resolution needed to detect these objects
increases the computational and memory costs of feature
extraction~\citep{QueryDet,li2026uhrdetr}.
Uniform downsampling can obscure small objects, while exhaustive
sliding-window detection processes overlapping regions repeatedly
and limits the context visible within each
crop~\citep{gao2018dynamic,li2026uhrdetr}.
Selective computation offers a way to manage this trade-off.
Coarse-to-fine detectors identify regions that warrant closer
inspection, and cluster-based approaches group nearby objects
for local detection~\citep{gao2018dynamic,yang2019clustered}.
Other methods allocate computation to selected feature locations
or tokens~\citep{QueryDet,SparseFormer}.
In sparse global--local detection, a downsampled view of the
scene can guide the selection of high-resolution patches and
subsequently provide global features for query
decoding~\citep{li2026uhrdetr}.
Such a strategy reduces the computational cost of processing
large images while retaining fine-grained visual information
within selected regions.

As Fig.~\ref{fig:head} illustrates, patch selection determines
which regions the detector observes at high resolution.
Even a patch that fully contains an object can exclude useful
scene cues.
For example, a patch cropped around a small aircraft may
preserve its outline while excluding a nearby runway.
The surrounding airport layout, including runways and aprons,
can provide valuable contextual information for interpreting
aircraft candidates~\citep{wang2019deepfusion}.
In the sparse global--local pipeline considered here, the local
backbone constructs features from the crop alone, while global
information participates in query decoding after local
multi-scale aggregation~\citep{li2026uhrdetr}.
Consequently, spatially corresponding scene information has
limited direct influence on the construction of local features
before aggregation.
We refer to this limitation as the
\emph{pre-aggregation representation bottleneck}.
This observation raises a fundamental question:
\emph{For a given set of patches, how should scene context
guide local feature construction before multi-scale
aggregation?}

In UHR segmentation, global and local branches exchange features
to combine scene context with local detail~\citep{chen2019glnet}.
Studies of feature fusion have also shown that downsampling can
suppress the fine spatial variations that delineate object
boundaries~\citep{chen2024freqfusion}.
For instance, an airport runway may remain visible in a
downsampled image even when the outline of an aircraft becomes
difficult to resolve.
This difference in spatial resolution suggests that global
and local observations provide complementary information
for object representation.
The global observation provides broader scene context, whereas
high-resolution patches retain fine-grained spatial details.
We therefore hypothesize that conditioning the structural
representation on global context while refining local details
independently can improve detection accuracy compared with
applying global conditioning to both components.

Motivated by these observations, we propose
\textbf{SAC-UHR}, a simple and effective framework for
spatially aligned context conditioning in UHR object detection.
As illustrated in Fig.~\ref{fig:sac_uhr_pipeline}, SAC-UHR
combines a low-resolution global observation with a sparse
set of high-resolution local patches.
The global backbone produces three levels of features.
The coarsest feature $G_5$ supplies the gain map head for
patch selection and provides global tokens for query decoding.
The intermediate global features $G_3$ and $G_4$ guide local
feature construction at the corresponding pyramid levels
$P_3$ and $P_4$ before the hybrid encoder aggregates features
across scales.
This design enables each selected patch to incorporate
location-specific scene information during local feature
construction.

\begin{figure*}[!t]
\centering
\includegraphics[width=\textwidth]{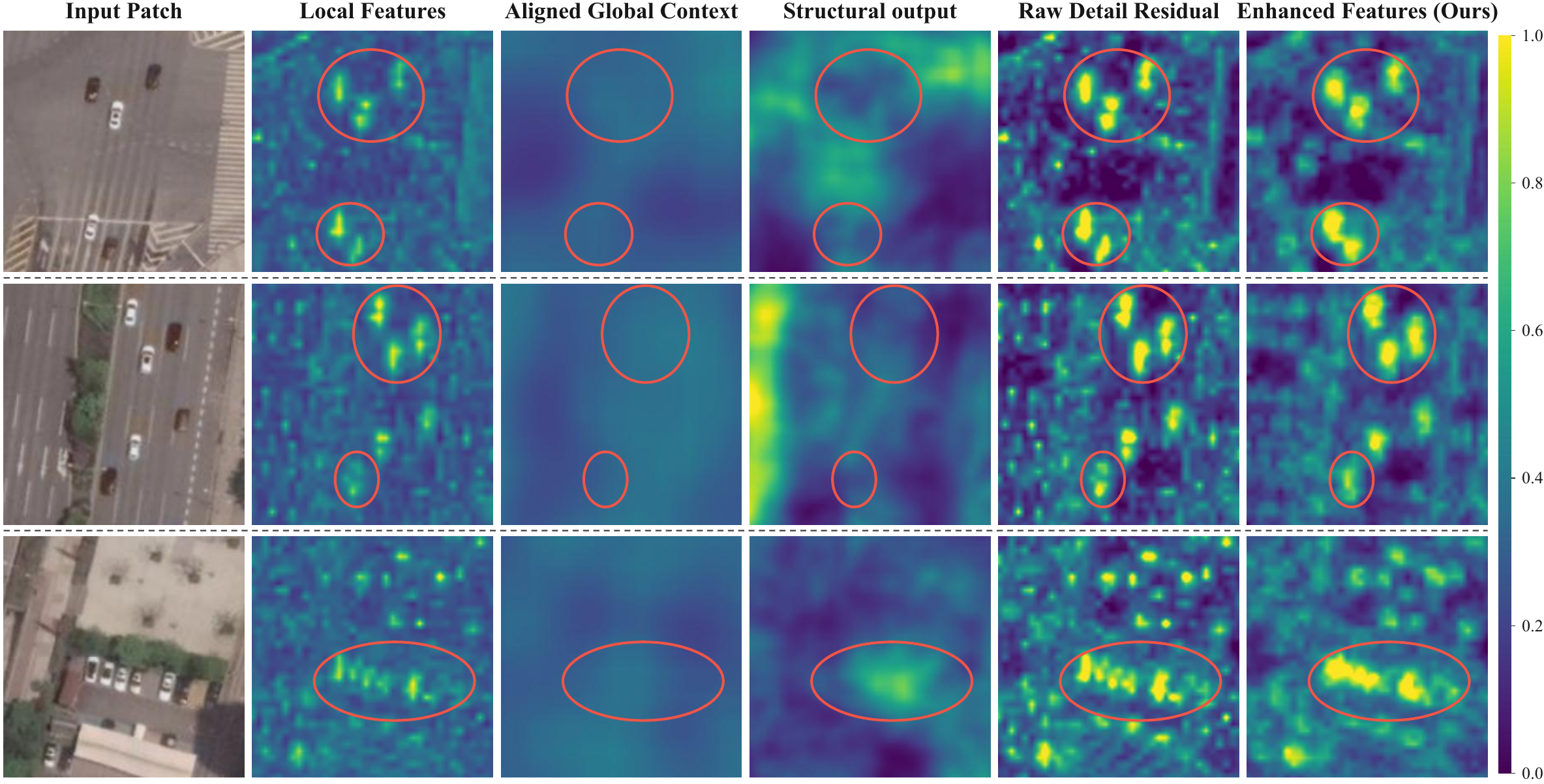}
\caption{
Visualization of intermediate feature responses within
the proposed SAC-UHR block on the STAR validation set.
From left to right, the columns show the input patch,
local features, spatially aligned global context,
context-conditioned structural features, raw detail
residuals before refinement, and the final enhanced
features.
Red ellipses highlight corresponding target regions
across different representations.
The heatmaps display normalized channel-wise
root-mean-square feature responses.
}
\label{fig:sac_feature_visualization}
\end{figure*}

The SAC-UHR block implements this design through three
complementary components.
\textbf{Spatially Aligned Context Mapping (SACM)} uses the
coordinates of each selected patch to sample spatially
corresponding global features, providing location-specific
context at multiple feature levels.
\textbf{Explicit Frequency Decomposition (EFD)} applies a fixed
Gaussian filter to the local feature and constructs a
reconstruction residual by subtracting a pooled and upsampled
version of the smoothed feature from the original input.
This construction draws on the use of coarse predictions
and residuals in image pyramids~\citep{burt1983laplacian}.
The resulting structural feature and residual serve
complementary processing roles and need not occupy disjoint
frequency bands.
\textbf{Asymmetric Semantic--Detail Interaction (ASDI)}
conditions the smoothed structural feature on the sampled
global context while independently refining the residual
using local information alone.
The two outputs are added element-wise to produce an
enhanced local representation with the same spatial and
channel dimensions as the input feature.
As illustrated in Fig.~\ref{fig:sac_feature_visualization},
the context-conditioned structural features exhibit broad
spatial variations, while the raw detail residuals highlight
localized variations around small objects in the selected
examples.

We conduct extensive experiments on two remote sensing
object detection benchmarks, SODA-A~\citep{cheng2022towards}
and STAR~\citep{star}, to demonstrate the effectiveness
and efficiency of SAC-UHR.
Comprehensive ablation studies further validate the proposed
design and its individual components.
To examine its extensibility, we additionally integrate
the proposed conditioning block into
Cascade R-CNN~\citep{cai2018cascade} equipped with
HS-FPN~\citep{shi2025hsfpn}, demonstrating its applicability
across different detection architectures and patch selection
strategies.

Our contributions are threefold.

\begin{itemize}

    \item We identify a \textbf{pre-aggregation representation
    bottleneck} in sparse global--local UHR detection and
    investigate how spatially corresponding scene context
    can guide local feature construction before multi-scale
    aggregation.

    \item We propose \textbf{SAC-UHR}, a simple and effective
    framework for UHR object detection that integrates
    Spatially Aligned Context Mapping (SACM), Explicit
    Frequency Decomposition (EFD), and Asymmetric
    Semantic--Detail Interaction (ASDI).
    The proposed framework conditions local structural
    representations on spatially aligned global context
    while independently refining patch-specific details.

    \item Extensive experiments on SODA-A and STAR
    demonstrate the effectiveness of SAC-UHR.
    Controlled ablations examine the contributions of
    individual components, interaction operators, spatial
    correspondence, and the placement of context
    conditioning.
    We further extend the proposed conditioning mechanism
    to an HS-FPN-based two-stage detector to investigate
    its \textbf{extensibility across detection architectures}
    under both exhaustive sliding-window detection and
    sparse patch selection.

\end{itemize}

\begin{figure*}[!t]
\centering
\includegraphics[width=\textwidth]{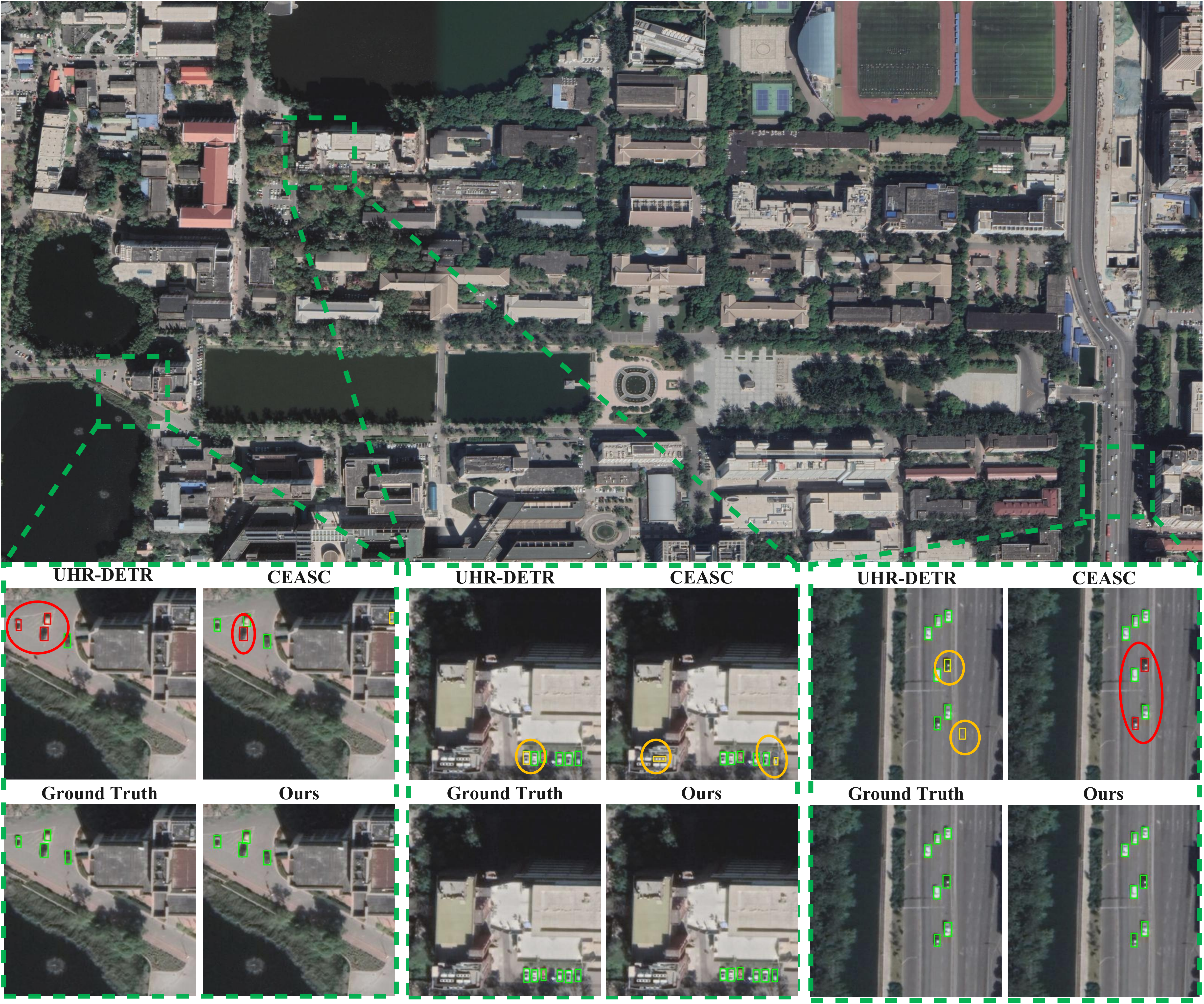}
\caption{
Full-scene qualitative comparison on STAR.
The upper panel shows three representative regions
in an ultra-high-resolution image.
The lower panels compare the detection results of
UHR-DETR, CEASC, and SAC-UHR (Ours) against the ground truth.
Colored ellipses highlight representative detection errors.
}
\label{fig:full_scene_qualitative_comparison}
\end{figure*}

\section{Related Work}
\label{sec:related_work}

\noindent\textbf{Efficient UHR and Tiny Object Detection.}
Detecting small, densely distributed objects in ultra-high-resolution
(UHR) aerial imagery requires balancing the preservation of spatial
detail against the computational cost of processing large
images~\citep{DOTA,cheng2022towards}.
Small object detectors often retain high-resolution features or
incorporate low-level features into feature pyramids to preserve
fine spatial detail~\citep{lin2017fpn,zhang2023fenet,yang2026dcas}.
Coarse-to-fine and region-selective approaches reduce redundant
computation by allocating high-resolution processing to regions
likely to contain objects~\citep{gao2018dynamic,yang2019clustered,
zhang2023spdet,chen2022gigadet,najibi2019autofocus}.
Other studies exploit spatial sparsity through dynamic feature
computation and selective token processing~\citep{du2023ceasc,
QueryDet,SparseFormer}.
Recent advances in global--local detection integrate sparse patch
selection with query-based decoding to capture both scene-level
information and fine-grained object features~\citep{li2026uhrdetr}.
These approaches primarily address where to allocate computation.
SAC-UHR examines how spatially corresponding scene context can
guide local feature construction within selected patches before
multi-scale aggregation.

\noindent\textbf{Context and Frequency-Aware Representation Learning.}
Context modeling enriches local representations by capturing
long-range dependencies and semantic relationships between
objects~\citep{wang2018nonlocal,liu2018sin,hu2018relation}.
Global--local approaches connect scene-level information with
fine-grained spatial details through cross-scale feature sharing
and contextual correlation~\citep{chen2019glnet,li2021locality,tang2026gicfafnet}.
Frequency-aware methods use multi-frequency representations,
spectral channel attention, and adaptive filtering to characterize
spatial variations at different scales~\citep{chen2019octconv,
qin2021fcanet,chen2024fadc,chen2024freqfusion,liang2026bioinspired}.
Frequency-aware fusion has also been explored in multimodal
object detection and UHR remote sensing
segmentation~\citep{wavemamba,chen2026f2net}.
For tiny object detection, recent studies explore frequency-selective
enhancement, background suppression, and spectral
disentanglement~\citep{sun2025set,shi2025hsfpn,guo2026sfdnet,hu2025fsenet}.
Related work combines local and global information across the
spatial and frequency domains before fusing features across
scales~\citep{lv2026microdetr}.
In sparse UHR detection, a remaining question is which components
of a selected patch should receive scene context.
SAC-UHR conditions the structural component on spatially aligned
global features and refines local detail independently before
multi-scale aggregation.

\section{Motivation}
\label{sec:motivation}

\subsection{Pre-Aggregation Representation Bottleneck}
\label{sec:bottleneck}

As illustrated in Fig.~\ref{fig:head}, a selected patch may
fully contain an object while excluding surrounding scene
information that helps interpret its local appearance.
Even when the selected patches successfully cover the target,
local feature construction remains constrained by the limited
field of view of each crop.
This observation motivates a closer examination of when and
how scene context should participate in local feature
construction.

Consider the sparse global--local detection pipeline
illustrated in Fig.~\ref{fig:sac_uhr_pipeline}.
Given a preprocessed image
$\mathbf{I}\in\mathbb{R}^{3\times H_I\times W_I}$,
the global branch applies $4\times4$ max pooling with
stride four and extracts a multi-scale feature pyramid
\begin{equation}
\mathbf{I}_g=\operatorname{Down}_4(\mathbf{I}),
\qquad
\{\mathbf{G}^{\ell}\}_{\ell\in\Lambda}
=E_g(\mathbf{I}_g),
\qquad
\Lambda=\{3,4,5\},
\end{equation}
where $E_g$ denotes the global encoder,
$\mathbf{G}^{\ell}\in
\mathbb{R}^{d\times H_g^{\ell}\times W_g^{\ell}}$
is the projected global feature at pyramid level $\ell$,
and $d$ is the projected channel dimension.

The coarsest feature $\mathbf{G}^{5}$ supplies global
tokens to the decoder and drives the selection of $K$
high-resolution patches through a gain
map~\citep{li2026uhrdetr}.
\begin{equation}
\begin{aligned}
\mathbf{R}_{\mathrm{gain}}
&=\mathcal{H}_{\mathrm{gain}}(\mathbf{G}^{5}),\\
\mathcal{W}_K
&=\mathcal{Q}_{\mathrm{route}}(\mathbf{R}_{\mathrm{gain}},K)
=\{\mathbf{b}_k\}_{k=1}^{K}.
\end{aligned}
\label{eq:sparse_global_local}
\end{equation}
Here, $\mathcal{H}_{\mathrm{gain}}$ denotes the gain map
head, $\mathcal{Q}_{\mathrm{route}}$ denotes the sparse
patch router, and $K$ specifies the patch budget.
Each window $\mathbf{b}_k=(x_k,y_k,W_p,H_p)$ specifies
its top-left coordinates, width, and height in the
coordinate system of $\mathbf{I}$.
We crop each selected window, apply boundary padding
when necessary, and extract multi-scale features using
a shared local encoder $E_{\mathrm{loc}}$.
\begin{equation}
\mathbf{I}_k=\operatorname{CropPad}(\mathbf{I},\mathbf{b}_k),
\qquad
\{\mathbf{F}_k^\ell\}_{\ell\in\Lambda}
=E_{\mathrm{loc}}(\mathbf{I}_k),
\label{eq:isolated_local_encoding}
\end{equation}
where
$\mathbf{I}_k\in\mathbb{R}^{3\times H_p\times W_p}$
denotes the extracted patch and
$\mathbf{F}_k^\ell\in
\mathbb{R}^{d\times h_\ell\times w_\ell}$
denotes its projected local feature at pyramid level
$\ell$.

In the absence of explicit context conditioning,
once the selected window $\mathbf{b}_k$ is fixed,
the local features in Eq.~\ref{eq:isolated_local_encoding}
depend only on the corresponding crop.
Consequently, changing the surrounding scene while
keeping the crop identical leaves the local features
entering the hybrid encoder unchanged at inference.
Although scene information remains available for
patch selection and subsequent query decoding,
its direct influence on local feature construction
before multi-scale aggregation is limited.
We refer to this restriction on information flow as the
\emph{pre-aggregation representation bottleneck}.

Addressing this bottleneck raises three closely related
design questions.

\noindent\textbf{When should scene context enter the local
pathway?}
Introducing scene context before the hybrid encoder
allows contextual information to influence both local
feature construction and subsequent cross-scale aggregation.
Introducing context after aggregation restricts its
influence to the resulting representations, leaving the
preceding cross-scale interactions unchanged.
To examine the effect of context placement, we compare
pre-aggregation and post-aggregation conditioning on
SODA-A in Tab.~\ref{tab:aggregation_placement}.
Pre-aggregation conditioning achieves an
$\mathrm{AP}_{50}$ of 56.7, compared with 55.5 for
post-aggregation conditioning, with the same number
of parameters.
This result supports incorporating scene context into
local representations before multi-scale aggregation.

\noindent\textbf{Which scene context should each patch
receive?}
Different regions of a UHR image may exhibit substantially
different spatial layouts and semantic characteristics.
A spatially averaged global descriptor supplies the same
scene representation to all selected patches and discards
the spatial arrangement of the global feature map.
The coordinates of each selected patch provide a natural
correspondence between local observations and global
features, allowing individual patches to receive
location-specific context while preserving the spatial
organization of the sampled features.

\begin{figure*}[!t]
\centering
\includegraphics[width=\textwidth]{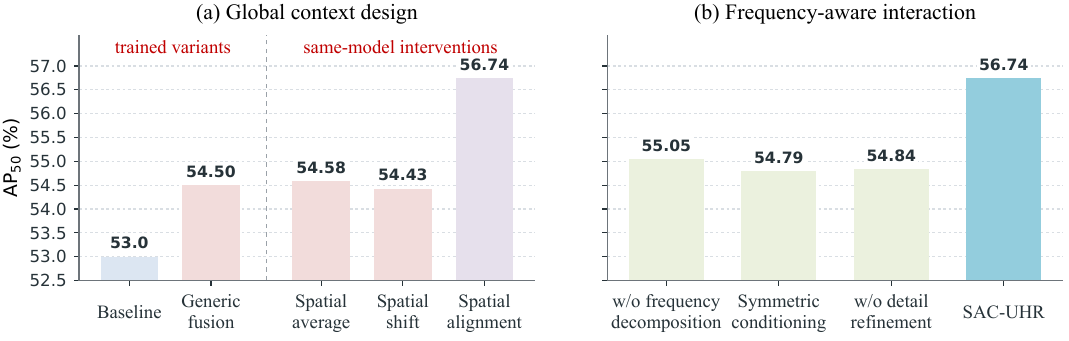}
\caption{
Context mapping and interaction operators on SODA-A.
\textbf{(a)} Independently trained context-fusion baselines
and spatial-mapping interventions on the same checkpoint.
The interventions measure the sensitivity of the trained
model to changes in spatial correspondence.
\textbf{(b)} Independently trained ablations of frequency
decomposition, asymmetric conditioning, and detail refinement.
}
\label{fig:representation_evidence}
\end{figure*}

We examine this correspondence through both inference-time
interventions and independently trained mapping strategies.
As shown in Fig.~\ref{fig:representation_evidence}(a),
replacing aligned context with spatially averaged or
shifted context at inference reduces the accuracy of
a model trained with aligned context.
When each mapping is trained independently, spatial
alignment achieves the highest $\mathrm{AP}_{50}$ with
the proposed interaction operators, reaching 56.74,
compared with 55.85 for spatial averaging and 55.98
for a fixed spatial shift
(see Tab.~\ref{tab:alignment_operator_ablation}).
The advantage of alignment is less apparent with
simple interaction operators.
These observations motivate the joint design of
spatial context mapping and feature interaction.

\noindent\textbf{Which local features should receive scene
context?}
The global branch observes the complete scene at a lower
spatial resolution than the local branch.
Within a max-pooling window, different fine-scale
patterns can produce the same maximum response.
Consequently, the original high-resolution crop may
retain spatial variations that are indistinguishable
in the downsampled global observation.
This difference motivates separate processing of
local structure and detail.
The broader field of view of the global branch provides
contextual information for interpreting local structure,
while the high-resolution local observation provides
direct evidence for refining fine details.

We investigate this hypothesis by varying the paths
that receive global context.
With the same context mapping and feature decomposition,
conditioning only the structural path achieves an
$\mathrm{AP}_{50}$ of 56.7 on SODA-A, compared with
54.8 when both paths receive global context
(see Tab.~\ref{tab:three_component_ablation}).
The interaction ablations in
Fig.~\ref{fig:representation_evidence}(b) further
show that directly passing the reconstruction residual
to the output without detail refinement reduces
detection accuracy.
Together, these results support conditioning local
structure on global context while independently
refining fine-grained details.

These considerations motivate the design of SAC-UHR.
At local pyramid levels $P_3$ and $P_4$, we introduce
spatially corresponding scene context before multi-scale
aggregation.
Specifically, we compute
\begin{equation}
\begin{aligned}
\mathbf{C}_k^\ell
&=\mathcal{M}_\ell(\mathbf{G}^\ell,\mathbf{b}_k),\\
\widetilde{\mathbf{F}}_k^\ell
&=\mathcal{X}_\ell(\mathbf{F}_k^\ell,\mathbf{C}_k^\ell),
\qquad \ell\in\{3,4\},
\end{aligned}
\label{eq:conditioned_local_representation}
\end{equation}
where the mapping operator $\mathcal{M}_\ell$ uses
the patch coordinates to sample spatially corresponding
global features and produces the context representation
$\mathbf{C}_k^\ell\in
\mathbb{R}^{d\times h_\ell\times w_\ell}$.
The interaction operator $\mathcal{X}_\ell$ constructs
a smoothed structural feature and a local reconstruction
residual from the input feature.
It conditions the structural feature on the sampled
context while independently refining the residual
using local information alone.
The two paths serve complementary processing roles
without requiring a strict separation into disjoint
frequency bands.

The resulting enhanced feature
$\widetilde{\mathbf{F}}_k^\ell$
preserves the spatial and channel dimensions of
$\mathbf{F}_k^\ell$.
The hybrid encoder subsequently aggregates the two
enhanced feature levels with the unchanged coarsest
level
$\widetilde{\mathbf{F}}_k^5=\mathbf{F}_k^5$.
This formulation allows scene context to guide local
feature construction while preserving the input
dimensions required by the multi-scale encoder.

\begin{table*}[t]
\centering
\caption{
Comparison of object detectors on STAR.
BB and LT denote boarding bridge and lattice tower, respectively.
mAP and $\mathrm{AP}_{S/M/L}$ report overall and size-specific
$\mathrm{AP}_{50}$, respectively.
Lat. and Mem. denote full-image inference latency and peak GPU memory.
@1K indicates a $1024\times1024$ input.
SAC-UHR@1 and SAC-UHR@2 use sliding windows and sparse patch
selection, respectively.
}
\label{tab:star_main_results}
\setlength{\tabcolsep}{3.0pt}
\renewcommand{\arraystretch}{1.08}
\small

\resizebox{\linewidth}{!}{%
\begin{tabular}{cllcccccccccccccc}
\toprule
\textbf{ID}
& \textbf{Method}
& \textbf{Backbone}
& \textbf{Car}
& \textbf{Boat}
& \textbf{Tank}
& \textbf{Truck}
& \textbf{BB}
& \textbf{Crane}
& \textbf{Airplane}
& \textbf{LT}
& \textbf{mAP}
& $\mathbf{AP}_{S}$
& $\mathbf{AP}_{M}$
& $\mathbf{AP}_{L}$
& \textbf{Lat. (s)}
& \textbf{Mem. (GB)}
\\
\midrule

\multicolumn{17}{l}{\textit{Exhaustive Sliding-Window Baselines (SW)}} \\
\addlinespace[1pt]

1 & Faster R-CNN & ResNet-50
& 5.5 & 11.8 & 36.9 & 11.7 & 53.2 & 17.8 & 60.1 & 36.8
& 29.2 & 11.8 & 26.2 & 28.8
& 4.919 & 5.15 \\

2 & FCOS & ResNet-50
& 24.75 & 6.68 & 28.81 & 3.73 & 27.12 & 13.09 & 64.13 & 35.94
& 25.53 & 13.20 & 25.80 & 25.10
& 2.330 & 1.96 \\

3 & RT-DETR & ResNet-50
& 28.29 & 12.31 & 29.44 & 6.08 & 40.46 & 11.83 & 63.93 & 31.70
& 28.01 & 11.46 & 28.99 & 24.66
& 2.391 & 1.62 \\

4 & HS-FPN & ResNet-50
& 66.21 & 11.68 & 42.33 & 13.17 & 41.99 & 41.07 & 82.32 & 33.99
& 41.60 & 20.08 & 41.20 & 41.87
& 33.173 & 4.21 \\

\midrule
\multicolumn{17}{l}{\textit{Global Downsampling Approaches}} \\
\addlinespace[1pt]

5 & RT-DETR@1K & ResNet-50
& 0.69 & 1.09 & 16.86 & 1.04 & 4.42 & 12.04 & 21.82 & 12.96
& 8.87 & 0.12 & 5.80 & 16.68
& 0.444 & 0.69 \\

6 & FOVEA@1K & ResNet-50
& 0.00 & 0.00 & 5.20 & 0.00 & 0.00 & 7.80 & 9.70 & 11.20
& 4.24 & 0.00 & 0.50 & 11.30
& 3.910 & 2.92 \\

7 & FCOS@1K & ResNet-50
& 0.0 & 0.1 & 6.4 & 2.9 & 0.7 & 8.2 & 18.3 & 7.8
& 5.6 & 0.0 & 2.9 & 12.3
& 0.039 & 0.45 \\

\midrule
\multicolumn{17}{l}{\textit{Micro-level Dynamic Routing \& SW}} \\
\addlinespace[1pt]

8 & SparseFormer$^{*}$ & SparseNet
& 6.6 & 0.9 & 24.2 & 6.8 & 31.6 & 13.5 & 61.4 & 14.8
& 19.98 & 6.6 & 18.8 & 22.5
& 4.446 & 2.81 \\

9 & CEASC & ResNet-18
& 22.50 & 6.50 & 29.30 & 3.10 & 29.50 & 14.30 & 68.10 & 37.90
& 26.40 & 11.60 & 26.70 & 25.00
& 6.110 & 0.29 \\

\midrule
\multicolumn{17}{l}{\textit{Macro-level Patch Selection}} \\
\addlinespace[1pt]

10 & SPDet & CSPDarknet
& 24.67 & 4.86 & 39.26 & 6.11 & 34.14 & 17.18 & 70.49 & 34.82
& 28.94 & 10.66 & 27.42 & 33.88
& 6.397 & 2.84 \\

11 & GigaDet & ResNet-50
& 9.78 & 0.27 & 29.03 & 0.97 & 11.78 & 9.38 & 52.17 & 6.66
& 15.01 & 3.10 & 13.86 & 19.38
& 0.680 & 1.06 \\

12 & UHR-DETR & ResNet-50
& 30.40 & 6.30 & 30.80 & 10.00 & 39.80 & 18.80 & 59.40 & 33.30
& 28.60 & 12.11 & 28.67 & 28.42
& 0.371 & 3.13 \\

13 & HS-FPN & ResNet-50
& 56.86 & 5.25 & 37.81 & 12.84 & 41.88 & 46.95 & 75.29 & 39.29
& 39.52 & 18.28 & 39.25 & 40.01
& 10.98 & 4.86 \\

\midrule
\multicolumn{17}{l}{\textit{Our Methods}} \\
\addlinespace[1pt]

\rowcolor{gray!15}
14 & \textbf{SAC-UHR} & ResNet-50
& 35.80 & 7.40 & 35.10 & 11.80 & 43.10 & 18.70 & 59.00 & 33.00
& 30.49 & 14.37 & 29.99 & 31.38
& 0.364 & 2.20 \\

\rowcolor{gray!15}
15 & \textbf{SAC-UHR@1} & ResNet-50
& 67.67 & 11.26 & 40.76 & 13.76 & 44.42 & 42.08 & 82.31 & 37.57
& 42.48 & 21.92 & 42.59 & 41.91
& 36.352 & 3.92 \\

\rowcolor{gray!15}
16 & \textbf{SAC-UHR@2} & ResNet-50
& 58.13 & 5.81 & 38.36 & 13.18 & 43.50 & 50.06 & 78.05 & 40.01
& 40.89 & 19.74 & 40.26 & 40.48
& 11.40 & 5.02 \\

\bottomrule
\end{tabular}
}
\end{table*}

\begin{table*}[t]
\centering
\caption{
Comparison of object detectors on SODA-A.
AI, HE, SV, LV, SH, CO, ST, SP, and WI denote airplane, helicopter,
small vehicle, large vehicle, ship, container, storage tank,
swimming pool, and windmill, respectively.
mAP and $\mathrm{AP}_{S/M/L}$ report overall and size-specific
$\mathrm{AP}_{50}$, respectively.
Lat. and Mem. denote full-image inference latency and peak GPU memory.
@1K indicates a $1024\times1024$ input.
SAC-UHR@1 and SAC-UHR@2 use sliding windows and sparse patch
selection, respectively.
}
\label{tab:soda_comparison_merged}
\label{tab:sodaa_main_results}
\setlength{\tabcolsep}{3.0pt}
\renewcommand{\arraystretch}{1.08}
\small

\resizebox{\linewidth}{!}{%
\begin{tabular}{cllccccccccccccccc}
\toprule
\textbf{ID}
& \textbf{Method}
& \textbf{Backbone}
& \textbf{AI}
& \textbf{HE}
& \textbf{SV}
& \textbf{LV}
& \textbf{SH}
& \textbf{CO}
& \textbf{ST}
& \textbf{SP}
& \textbf{WI}
& \textbf{mAP}
& $\mathbf{AP}_{S}$
& $\mathbf{AP}_{M}$
& $\mathbf{AP}_{L}$
& \textbf{Lat. (s)}
& \textbf{Mem. (GB)}
\\
\midrule

\multicolumn{18}{l}{\textit{Exhaustive Sliding-Window Baselines (SW)}} \\
\addlinespace[1pt]

1 & RT-DETR & ResNet-50
& 87.3 & 54.0 & 49.4 & 41.9 & 68.6 & 39.2 & 69.9 & 71.4 & 49.0
& 59.0 & 29.9 & 66.9 & 48.2
& 4.312 & 2.28 \\

2 & FCOS & ResNet-50
& 83.3 & 32.1 & 49.8 & 33.4 & 64.7 & 34.7 & 65.0 & 69.5 & 53.4
& 54.0 & 26.7 & 61.8 & 42.8
& 4.801 & 2.31 \\

3 & HS-FPN & ResNet-50
& 91.3 & 46.8 & 60.1 & 51.4 & 87.9 & 62.0 & 75.5 & 85.8 & 59.7
& 68.9 & 36.35 & 74.58 & 63.29
& 31.94 & 5.12 \\

\midrule
\multicolumn{18}{l}{\textit{Global Downsampling Approaches}} \\
\addlinespace[1pt]

4 & RT-DETR@1K & ResNet-50
& 29.5 & 23.9 & 2.8 & 5.3 & 8.7 & 18.5 & 11.6 & 47.5 & 18.5
& 18.5 & 1.6 & 21.5 & 33.9
& 0.098 & 0.51 \\

5 & FOVEA@1K & ResNet-50
& 5.5 & 0.5 & 0.5 & 2.0 & 1.5 & 1.5 & 3.0 & 3.3 & 1.0
& 2.1 & 0.7 & 2.5 & 4.1
& 2.162 & 2.48 \\

6 & FCOS@1K & ResNet-50
& 7.3 & 0.2 & 1.0 & 0.8 & 2.8 & 6.3 & 2.7 & 17.1 & 4.2
& 4.7 & 0.8 & 5.4 & 14.9
& 0.087 & 0.47 \\

\midrule
\multicolumn{18}{l}{\textit{Micro-level Dynamic Routing \& SW}} \\
\addlinespace[1pt]

7 & SparseFormer$^{*}$ & SparseNet
& 80.5 & 62.1 & 47.6 & 37.8 & 61.9 & 46.3 & 63.8 & 83.6 & 41.1
& 58.3 & 24.5 & 67.5 & 53.1
& 4.746 & 2.46 \\

8 & CEASC & ResNet-50
& 81.1 & 61.9 & 45.2 & 37.1 & 63.1 & 43.5 & 66.0 & 80.7 & 55.6
& 59.4 & 26.1 & 70.2 & 48.8
& 4.512 & 5.43 \\

\midrule
\multicolumn{18}{l}{\textit{Macro-level Patch Selection}} \\
\addlinespace[1pt]

9 & SPDet & CSPDarknet
& 65.0 & 9.0 & 32.4 & 21.4 & 43.4 & 39.3 & 55.6 & 70.3 & 18.5
& 39.4 & 13.6 & 48.0 & 39.8
& 1.902 & 0.80 \\

10 & GigaDet & ResNet-50
& 69.3 & 16.6 & 45.4 & 11.0 & 66.0 & 31.7 & 45.5 & 21.9 & 14.1
& 35.7 & 23.9 & 40.7 & 25.1
& 0.643 & 6.67 \\

11 & UHR-DETR & ResNet-50
& 82.9 & 54.1 & 45.6 & 21.5 & 57.0 & 36.5 & 68.1 & 50.2 & 60.8
& 53.0 & 30.8 & 59.6 & 41.0
& 0.649 & 5.79 \\

12 & HS-FPN & ResNet-50
& 77.90 & 27.76 & 48.15 & 47.46 & 79.16 & 54.10 & 74.74 & 75.52 & 53.81
& 59.84 & 30.15 & 65.87 & 57.62
& 8.91 & 19.22 \\

\midrule
\multicolumn{18}{l}{\textit{Our Methods}} \\
\addlinespace[1pt]

\rowcolor{gray!15}
13 & \textbf{SAC-UHR} & ResNet-50
& 84.5 & 56.8 & 47.1 & 26.6 & 65.9 & 43.9 & 70.6 & 52.2 & 63.1
& 56.7 & 31.2 & 62.9 & 53.5
& 0.616 & 5.03 \\

\rowcolor{gray!15}
14 & \textbf{SAC-UHR@1} & ResNet-50
& 91.75 & 47.16 & 60.43 & 51.79 & 88.25 & 62.45 & 75.95 & 86.33 & 60.08
& 69.35 & 36.46 & 74.81 & 65.46
& 32.54 & 4.73 \\

\rowcolor{gray!15}
15 & \textbf{SAC-UHR@2} & ResNet-50
& 78.89 & 28.37 & 49.09 & 47.58 & 80.70 & 54.66 & 75.01 & 75.51 & 54.49
& 60.48 & 31.72 & 65.88 & 57.96
& 8.97 & 19.36 \\

\bottomrule
\end{tabular}
}
\end{table*}

% =========================================================
\begin{table*}[t]
\centering
\caption{
EFD reconstruction-scale sensitivity on SODA-A.
We vary $r$ and hold the other settings fixed.
Gray marks the default setting, and bold indicates the
best value in each metric.
}
\label{tab:efd_scale_sensitivity}
\scriptsize
\setlength{\tabcolsep}{4.5pt}
\renewcommand{\arraystretch}{1.10}
\resizebox{0.65\linewidth}{!}{
\begin{tabular}{@{}cccccccc@{}}
\toprule
\textbf{Scale $r$}
& $\mathbf{AP}_{50}$
& $\mathbf{AP}_{50}^{\mathrm{S}}$
& $\mathbf{AP}_{50}^{\mathrm{M}}$
& $\mathbf{AP}_{50}^{\mathrm{L}}$
& \textbf{AP}
& $\mathbf{AP}_{75}$
& \textbf{AR} \\
\midrule

1
& 54.60 & 32.33 & 61.27 & 40.80
& 29.68 & 27.90 & 43.56 \\

\rowcolor{gray!15}
2
& \textbf{56.74} & 31.16 & 62.91 & \textbf{53.51}
& 29.47 & 26.68 & 43.22 \\

4
& {56.49} & \textbf{32.85} & \textbf{63.32} & 50.99
& \textbf{31.09} & \textbf{29.60} & \textbf{44.36} \\

\bottomrule
\end{tabular}
}
\end{table*}

\begin{table}[t]
\centering
\caption{
Operator-level ablation on SODA-A.
Simple fusion uses concatenation and a $1\times1$ convolution
with normalization and activation.
Simple refinement uses a $3\times3$ depthwise convolution
followed by a $1\times1$ pointwise convolution.
Variant F approximates the parameter capacity of the proposed design.
}
\label{tab:operator_ablation}
\setlength{\tabcolsep}{5.0pt}
\renewcommand{\arraystretch}{1.15}
\small

\resizebox{0.85\linewidth}{!}{
\begin{tabular}{cllcccc}
\toprule
\textbf{ID}
& \textbf{Semantic Interaction}
& \textbf{Detail Refinement}
& $\mathbf{AP}_{50}\uparrow$
& $\mathbf{AP}_{S}\uparrow$
& $\mathbf{AP}_{M}\uparrow$
& $\mathbf{AP}_{L}\uparrow$
\\
\midrule

A & Simple Fusion
& Simple Conv.
& 54.78 & 30.64 & 61.92 & 51.91 \\

B & Proposed
& Simple Conv.
& 55.62 & 30.82 & 62.40 & 52.85 \\

C & Simple Fusion
& Proposed
& 55.52 & 31.04 & 62.21 & 52.28 \\

\rowcolor{gray!15}
\textbf{D} & \textbf{Proposed (Ours)}
& \textbf{Proposed (Ours)}
& \textbf{56.74} & \textbf{31.16}
& \textbf{62.91} & \textbf{53.51} \\

E & Proposed
& Identity
& 54.84 & 30.41 & 62.13 & 52.62 \\

F & Capacity-Matched Fusion
& Capacity-Matched Conv.
& 55.63 & 30.93 & 62.45 & 52.82 \\

\bottomrule
\end{tabular}
}
\end{table}

\begin{figure*}[!htb]
\centering
\includegraphics[width=\textwidth]{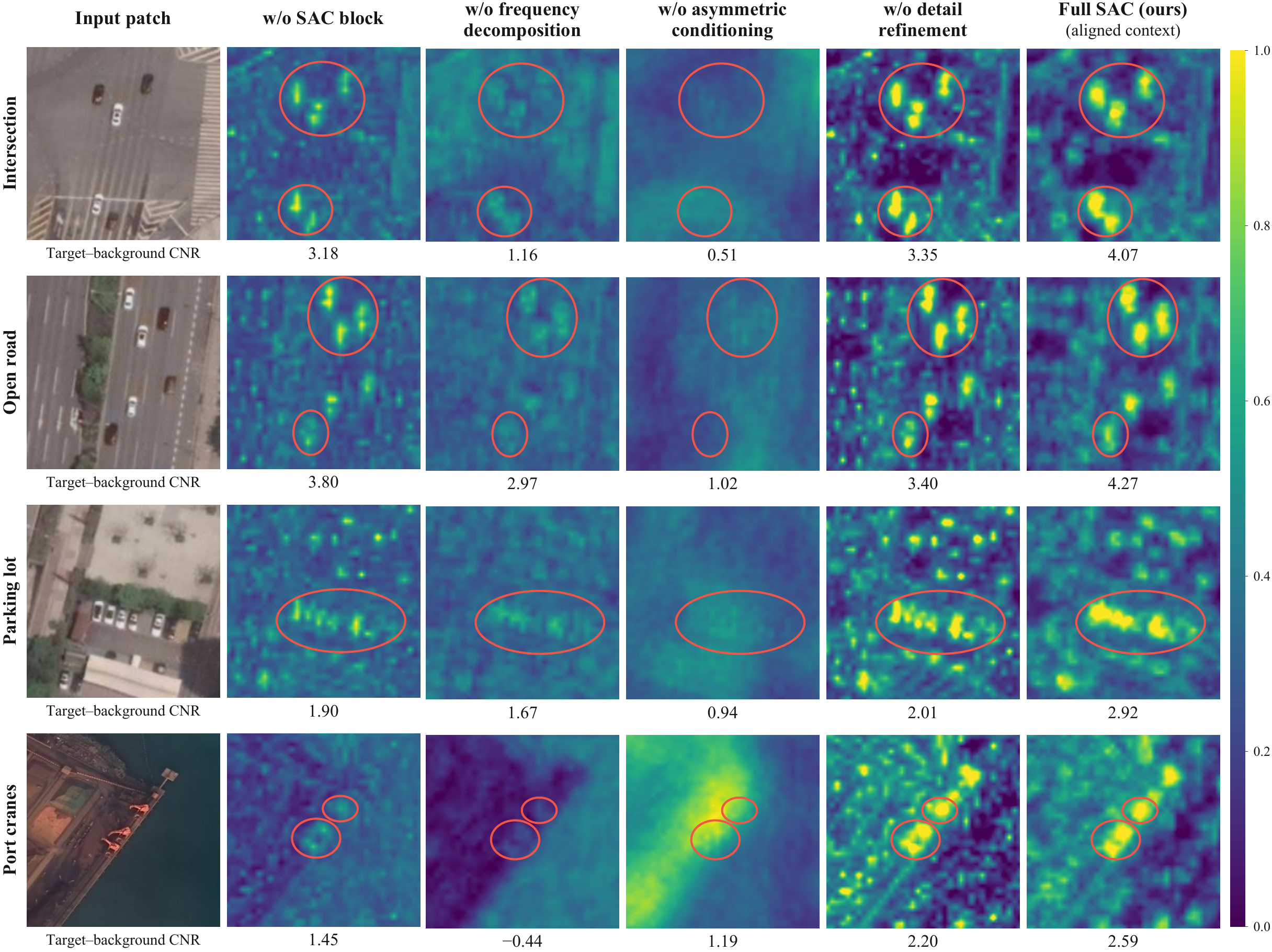}
\caption{
Feature responses under inference-time interventions
using a single epoch-1 checkpoint of the HS-FPN extension.
Red ellipses indicate corresponding targets in four
regions from two STAR validation images.
Higher contrast-to-noise ratios (CNR) indicate stronger
target--background separation.
}
\label{fig:sac_ablation_visualization}
\end{figure*}

\begin{figure*}[!htb]
\centering
\includegraphics[width=\textwidth]{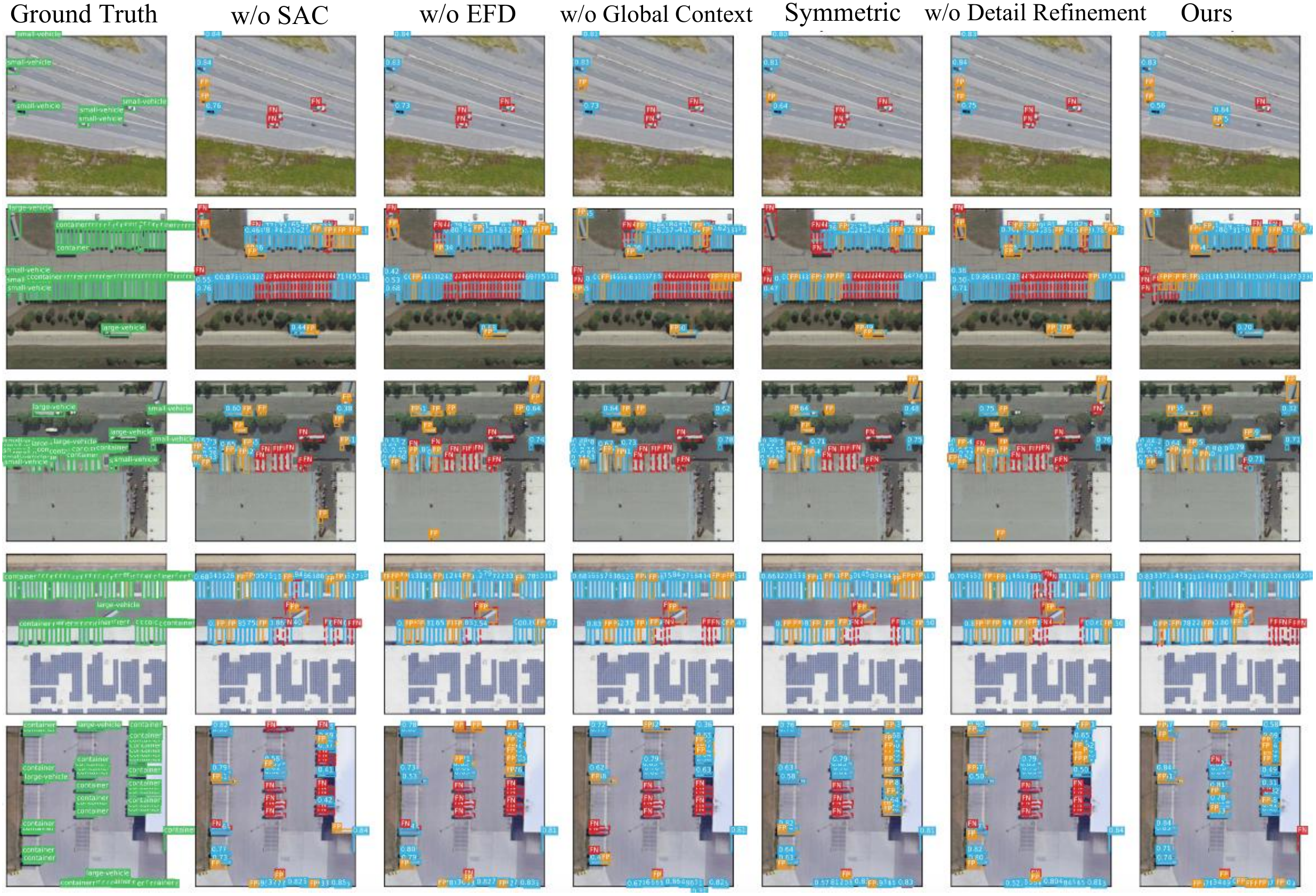}
\caption{
Qualitative comparison of SAC-UHR and its ablated
variants on SODA-A.
Green, cyan, dashed red, and orange boxes denote
ground truth, true positives, false negatives,
and false positives, respectively.
}
\label{fig:qualitative_ablation}
\end{figure*}

\begin{table}[t]
\centering
\caption{
Joint ablation of spatial context alignment and interaction
operators on SODA-A.
Simple operators use conventional fusion and convolutional
refinement, while proposed operators use ASDI.
All results are reported as $\mathrm{AP}_{50}$.
}
\label{tab:alignment_operator_ablation}
\setlength{\tabcolsep}{12.0pt}
\renewcommand{\arraystretch}{1.20}
\small

\resizebox{0.75\linewidth}{!}{
\begin{tabular}{lcc}
\toprule

\textbf{Context Strategy}
& \shortstack{\textbf{Simple Operators}\\
$\mathbf{AP}_{50}\uparrow$}
& \shortstack{\textbf{Proposed Operators}\\
$\mathbf{AP}_{50}\uparrow$}
\\
\midrule

Spatial Averaging
& 54.23
& 55.85 \\

Fixed Spatial Shift
& 54.88
& 55.98 \\

\rowcolor{gray!15}
Spatial Alignment (Ours)
& 54.78

& 56.74 \\

\bottomrule
\end{tabular}
}
\end{table}

\begin{table}[t]
\centering
\caption{
Effect of SAC-UHR block placement before and after the hybrid
encoder on SODA-A.
Baseline and full-model results follow
Tab.~\ref{tab:sodaa_main_results}.
}
\label{tab:aggregation_placement}
\small
\setlength{\tabcolsep}{4.0pt}
\renewcommand{\arraystretch}{1.20}

\resizebox{0.95\linewidth}{!}{%
\begin{tabular}{cllccccc}
\toprule

\textbf{ID}
& \textbf{Method}
& \textbf{Insertion Stage}
& \textbf{Params (M)}
& $\mathbf{AP}_{50}\uparrow$
& $\mathbf{AP}_{S}\uparrow$
& $\mathbf{AP}_{M}\uparrow$
& $\mathbf{AP}_{L}\uparrow$
\\

\midrule

A
& Baseline (UHR-DETR)
& --
& 56.45
& 53.0
& 30.8
& 59.6
& 41.0
\\

B
& Post-Aggregation
& After Hybrid Encoder
& 57.56
& 55.5
& 30.3
& 61.9
& 48.6
\\

\rowcolor{gray!15}
\textbf{C}
& \textbf{Pre-Aggregation (Ours)}
& Before Hybrid Encoder
& 57.56
& \textbf{56.7}
& \textbf{31.2}
& \textbf{62.9}
& \textbf{53.5}
\\

\bottomrule
\end{tabular}%
}
\end{table}

\begin{table}[t]
\centering
\caption{
Comparison of UHR-DETR and SAC-UHR under different patch
sizes on SODA-A. The number of selected patches $K$ is
adjusted to maintain the same local-pixel budget across
different patch sizes.
}
\label{tab:patch_size_comparison}
\setlength{\tabcolsep}{7.0pt}
\renewcommand{\arraystretch}{1.20}
\small

\resizebox{0.70\linewidth}{!}{
\begin{tabular}{lccccc}
\toprule

\textbf{Method}
& \textbf{Patch Size}
& $\mathbf{K}$
& $\mathbf{AP}_{50}\uparrow$
& $\mathbf{AP}_{[0.50:0.95]}\uparrow$
& $\mathbf{AP}_{75}\uparrow$
\\
\midrule

UHR-DETR
& $512\times512$
& 40
& 49.30
& 25.00
& 22.40 \\

\rowcolor{gray!15}
\textbf{SAC-UHR (Ours)}
& $512\times512$
& 40
& \textbf{50.77}
& \textbf{25.81}
& \textbf{23.13} \\

\midrule

UHR-DETR
& $1024\times1024$
& 10
& 51.80
& 25.90
& 22.80 \\

\rowcolor{gray!15}
\textbf{SAC-UHR (Ours)}
& $1024\times1024$
& 10
& \textbf{52.72}
& \textbf{26.39}
& \textbf{23.19} \\

\bottomrule
\end{tabular}
}
\end{table}

\begin{figure*}[!t]
\centering
\includegraphics[width=1.0\textwidth]
{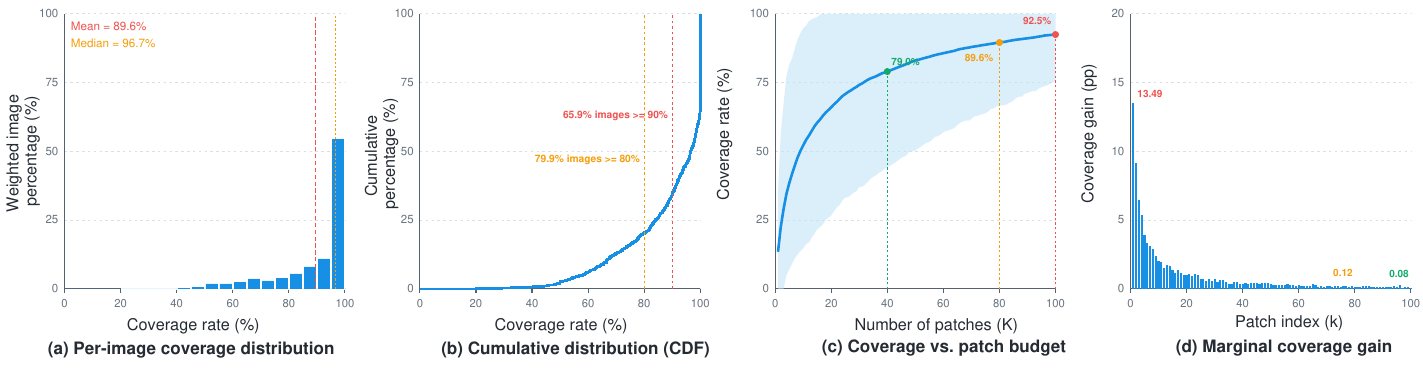}
\caption{
Routing coverage on SODA-A and STAR validation sets with equal
dataset weighting, measured by mean per-instance area coverage
within each non-empty image.
\textbf{(a--b)} Coverage distribution and CDF at $K=80$.
\textbf{(c)} Mean coverage versus patch budget with weighted
10th--90th percentiles.
\textbf{(d)} Marginal gain per additional patch.
The common budget of $K=80$ in (a--b) is used for this
diagnostic. The default inference budgets are $80$ for SODA-A
and $40$ for STAR.
}
\label{fig:routing_coverage_analysis}
\end{figure*}

\begin{table*}[t]
\centering
\caption{
SAC-UHR placement at $P_3$ and $P_4$ on SODA-A
under identical training and evaluation settings.
Gray marks the default placement.
}
\label{tab:crossfreq_placement}
\scriptsize
\setlength{\tabcolsep}{4.0pt}
\renewcommand{\arraystretch}{1.10}
\resizebox{0.55\linewidth}{!}{
\begin{tabular}{@{}ccccccccc@{}}
\toprule
\textbf{P3} & \textbf{P4}
& $\mathbf{AP}_{50}$
& $\mathbf{AP}_{50}^{\mathrm{S}}$
& $\mathbf{AP}_{50}^{\mathrm{M}}$
& $\mathbf{AP}_{50}^{\mathrm{L}}$
& \textbf{AP}
& $\mathbf{AP}_{75}$
& \textbf{AR} \\
\midrule

\cmark & \xmark
& 52.35 & 30.57 & 58.86 & 42.94
& 27.49 & 24.91 & 41.57 \\

\xmark & \cmark
& 56.06 & \textbf{31.44} & 62.72 & 49.12
& 28.93 & 25.54 & 42.56 \\

\rowcolor{gray!15}
\cmark & \cmark
& \textbf{56.74} & 31.16 & \textbf{62.91} & \textbf{53.51}
& \textbf{29.47} & \textbf{26.68} & \textbf{43.22} \\

\bottomrule
\end{tabular}
}
\end{table*}

\section{SAC-UHR}
\label{sec:method}

\subsection{Framework Overview}
\label{sec:overview}

SAC-UHR conditions local features on spatially corresponding
scene context before the hybrid encoder aggregates them across
scales (Fig.~\ref{fig:sac_uhr_pipeline}).
The SAC-UHR block uses global context to interpret local
structure and refines fine detail within each patch.
As in Section~\ref{sec:bottleneck}, $k$ indexes a selected patch
and $\ell\in\Lambda=\{3,4,5\}$ indexes a pyramid level.

\paragraph{Global features}
A ResNet-18 processes the downsampled image $\mathbf{I}_g$
and produces three feature maps projected to $d=256$ channels.
The coarsest map $\mathbf{G}^{5}$ feeds the gain map head
and supplies global tokens for decoding.
The head applies a $3\times3$ convolution, group
normalization (GN) with 32 groups, ReLU, and a $1\times1$
convolution. At each location, a softmax over seven logits
gives a distribution over gain values from 0 to 6.
Its expectation gives the predicted gain.
To obtain global tokens, we flatten $\mathbf{G}^{5}$ along
its spatial dimensions and apply a linear projection followed
by layer normalization (LN).
The other two maps, $\mathbf{G}^{3}$ and $\mathbf{G}^{4}$,
supply spatial context to the SAC-UHR block.

The router selects $K$ windows from the gain map
$\mathbf{R}_{\mathrm{gain}}$ in Eq.~\ref{eq:sparse_global_local}.
Each candidate window is centered on a gain map cell.
At each step, the router selects the highest-scoring remaining
candidate whose center lies in the valid image region.
It then reduces the scores of overlapping candidates in
proportion to their overlap with the selected window.
The default budget is $K=80$ on SODA-A and $K=40$ on STAR.

\paragraph{Local feature construction}
A shared ResNet-50 processes the selected crops as in
Eq.~\ref{eq:isolated_local_encoding}. For the default
$512\times512$ crop, the three spatial resolutions are
$64\times64$, $32\times32$, and $16\times16$. The projected features
$\mathbf{F}_k^\ell\in\mathbb{R}^{d\times h_\ell\times w_\ell}$
at $P_3$, $P_4$, and $P_5$ have strides $s_3=8$, $s_4=16$,
and $s_5=32$ relative to the input patch, respectively.

At $P_3$ and $P_4$, SAC-UHR implements the two mappings in
Eq.~\ref{eq:conditioned_local_representation}.
Spatially Aligned Context Mapping (SACM) uses the patch
coordinates to sample the corresponding global feature map.
In parallel, Explicit Frequency Decomposition (EFD) constructs
a smoothed structural feature and a local residual.
Asymmetric Semantic--Detail Interaction (ASDI) conditions only
the structural feature on the sampled context and refines the
residual locally. The two outputs are added element-wise.
For each patch, the hybrid encoder aggregates the enhanced
features with the unchanged $P_5$ feature,
$\widetilde{\mathbf{F}}_k^5=\mathbf{F}_k^5$.
We vary the insertion stage in Tab.~\ref{tab:aggregation_placement}
and the pyramid levels in Tab.~\ref{tab:crossfreq_placement}.

\paragraph{Global--local query decoding}
The patch budget $K$ determines how many crops the local
backbone processes. The number of object queries is set separately. We sum the predicted gains over valid locations
in each image before applying overlap penalties. We scale
the largest such sum in the batch and constrain the query
count to a predefined range, capped by the number of
available local tokens.
Quality-aware query selection ranks valid local tokens across
the selected patches by their maximum class score and retains
the source patch of each selected query.
In each decoder layer, queries first interact through
self-attention, then attend to global scene tokens, and
finally attend to local tokens from their respective source
patches~\citep{li2026uhrdetr}.

Let $E_{\mathrm{ms}}$ denote the hybrid encoder and
$\mathbf{Z}_{\mathrm{enc}}$ the resulting collection of
encoded patch features. The decoding stage $D_{\mathrm{gl}}$
includes global token projection, query selection, decoding,
prediction heads, and conversion of predicted boxes from
patch to image coordinates. We write the forward pass as
\begin{equation}
\begin{aligned}
\mathbf{Z}_{\mathrm{enc}}
&=
E_{\mathrm{ms}}
\left(
\{\widetilde{\mathbf{F}}_k^\ell\}
_{k=1,\ldots,K;\,\ell\in\Lambda}
\right),\\
\widehat{\mathcal{Y}}
&=
D_{\mathrm{gl}}
\left(
\mathbf{Z}_{\mathrm{enc}},
\mathbf{G}^{5},
\mathcal{W}_K,
\mathbf{R}_{\mathrm{gain}}
\right).
\end{aligned}
\label{eq:complete_detection_pipeline}
\end{equation}
Within $D_{\mathrm{gl}}$, $\mathbf{R}_{\mathrm{gain}}$
determines the query count. For brevity, we suppress
batch indices and validity masks throughout this equation.
The output $\widehat{\mathcal{Y}}$ contains predicted boxes,
class labels, and confidence scores in the coordinate
frame of the preprocessed image $\mathbf{I}$.
For STAR, this coordinate frame corresponds to each prepared
$8192\times8192$ image. We evaluate these images separately
without merging predictions across crops from the same source image.
Algorithm~\ref{alg:crossfreq} summarizes the forward pass.

\paragraph{Integration with a two-stage detector}
To examine whether the same conditioning mechanism applies
to a two-stage detector, we integrate the SAC-UHR block
into Cascade R-CNN~\citep{cai2018cascade}
with HS-FPN~\citep{shi2025hsfpn}. A ResNet-18 branch supplies
global features. We apply the block to the projected local
features at strides 8 and 16 before HS-FPN combines information
across scales. The region proposal network and cascade heads
remain in place. In Tabs.~\ref{tab:star_main_results}
and~\ref{tab:soda_comparison_merged}, SAC-UHR@1 processes
all sliding windows and SAC-UHR@2 processes selected windows.
Section~\ref{sec:training_objective} describes the objective
for the primary model with the query decoder.

\subsection{Spatially Aligned Context Mapping}
\label{sec:sacm}

For $\ell\in\{3,4\}$, SACM samples location-specific context
from the projected global feature
$\mathbf{G}^{\ell}\in
\mathbb{R}^{d\times H_g^\ell\times W_g^\ell}$,
where $H_g^\ell$ and $W_g^\ell$ are its spatial dimensions.
The mapping $\Gamma_\ell$ uses the window $\mathbf{b}_k$
to express each local feature location in normalized global
coordinates. The resulting grid has shape
$h_\ell\times w_\ell\times2$.
With fixed channel-wise $5\times5$ Gaussian smoothing
$\mathcal{S}$, the aligned context is
\begin{equation}
\begin{aligned}
\mathbf{C}_k^\ell
&=\mathcal{M}_\ell(\mathbf{G}^{\ell},\mathbf{b}_k)\\
&=\mathbf{V}_k^\ell\odot
\operatorname{GridSample}\!\left(
\mathbf{V}_g^\ell\odot\mathcal{S}(\mathbf{G}^{\ell}),
\Gamma_\ell(\mathbf{b}_k)
\right),
\end{aligned}
\label{eq:sacm}
\end{equation}
where $\mathbf{V}_g^\ell\in\{0,1\}^{H_g^\ell\times W_g^\ell}$
and $\mathbf{V}_k^\ell\in\{0,1\}^{h_\ell\times w_\ell}$
mark valid, unpadded locations on the global and local
feature grids.
The operator $\odot$ denotes element-wise multiplication
with broadcasting. In Eq.~\ref{eq:sacm}, the spatial
masks are broadcast across channels.
The operator $\operatorname{GridSample}$
performs bilinear sampling.
The global mask sets invalid locations to zero after smoothing.
The local mask does the same after sampling.
Each location in the patch can thus receive a different context
vector. Tab.~\ref{tab:alignment_operator_ablation} compares
this mapping with spatial averaging and a fixed spatial shift
for two choices of interaction operators.

\paragraph{Sampling coordinates}
All coordinates refer to the preprocessed input
$\mathbf{I}$, and selected patches undergo no additional
patch-wise resizing.
For local indices
$u\in\{0,\ldots,w_\ell-1\}$ and
$v\in\{0,\ldots,h_\ell-1\}$, the implemented local
sampling lattice has offset $a_{\mathrm{loc}}=0.5$
and stride $s_\ell$.
The corresponding global lattice has offset $a_g=2$
and stride $4s_\ell$ in the same image coordinate frame.
The local offset places the first sample at the center
of the first pixel in the crop. The global offset places
the first sample at the center of the first $4\times4$
pooling window. These coordinates describe the feature
sampling grids. The router uses gain map cell centers
to place the crop windows.

The image-space location associated with $(u,v)$ is
\begin{equation}
\mathbf{p}_k^\ell(u,v)
=
\left(
x_k+s_\ell u+a_{\mathrm{loc}},
y_k+s_\ell v+a_{\mathrm{loc}}
\right).
\label{eq:patch_to_image_mapping}
\end{equation}
Its continuous indices on the global feature map are
\begin{equation}
\begin{aligned}
\xi_k^\ell(u)
&=
\frac{x_k+s_\ell u+a_{\mathrm{loc}}-a_g}{4s_\ell},\\
\eta_k^\ell(v)
&=
\frac{y_k+s_\ell v+a_{\mathrm{loc}}-a_g}{4s_\ell}.
\end{aligned}
\label{eq:continuous_global_index}
\end{equation}
Using \texttt{align\_corners=False}, the normalized
sampling coordinates are
\begin{equation}
\Gamma_\ell(\mathbf{b}_k)[v,u]
=
\left(
2\frac{\xi_k^\ell(u)+0.5}{W_g^\ell}-1,\,
2\frac{\eta_k^\ell(v)+0.5}{H_g^\ell}-1
\right).
\label{eq:normalized_sampling_grid}
\end{equation}
Bilinear sampling uses zero padding outside the
global feature-map support.

\paragraph{Validity masks}
Let $\Omega_I$ denote the valid, unpadded rectangular
support of $\mathbf{I}$. We treat this support as implicit
in $\mathcal{M}_\ell$ and $\mathcal{Q}_{\mathrm{route}}$.
The indicator $\mathbf{1}_{\Omega_I}$ equals one inside
$\Omega_I$ and zero elsewhere. We evaluate it at the
corresponding image-space locations on both grids.
\begin{equation}
\begin{aligned}
\mathbf{V}_g^\ell[j_g,i_g]
&=
\mathbf{1}_{\Omega_I}
\left(a_g+4s_\ell i_g,\,
      a_g+4s_\ell j_g\right),\\
\mathbf{V}_k^\ell[v,u]
&=
\mathbf{1}_{\Omega_I}
\left(\mathbf{p}_k^\ell(u,v)\right).
\end{aligned}
\label{eq:validity_masks}
\end{equation}
The indices $i_g$ and $j_g$ specify the horizontal and vertical
positions on the global feature map, respectively.
Masking zeros invalid locations but does not renormalize
interpolation weights near boundaries or remove all
boundary effects introduced by smoothing.

\subsection{Explicit Frequency Decomposition}
\label{sec:efd}

To let ASDI condition structure and refine local detail separately,
EFD constructs a smoothed structural feature
$\mathbf{L}_k^\ell$, its coarse reconstruction
$\overline{\mathbf{L}}_k^\ell$, and a local residual
$\mathbf{H}_k^\ell$.
Following the coarse prediction and residual construction
of image pyramids~\citep{burt1983laplacian}, we compute
\begin{align}
\mathbf{L}_k^\ell
&=\mathcal{S}(\mathbf{F}_k^\ell),\qquad
\overline{\mathbf{L}}_k^\ell
=\mathcal{U}_r\!\left(\mathcal{A}_r(\mathbf{L}_k^\ell)\right),
\label{eq:local_low_frequency}\\
\mathbf{H}_k^\ell
&=\mathbf{F}_k^\ell-\overline{\mathbf{L}}_k^\ell,
\label{eq:local_high_frequency}
\end{align}
where $\mathcal{A}_r$ is average pooling with kernel and
stride $r$, and $\mathcal{U}_r$ bilinearly resizes its
output to $(h_\ell,w_\ell)$ using
\texttt{align\_corners=False}. We use $r=2$ by default
and compare $r\in\{1,2,4\}$ in
Tab.~\ref{tab:efd_scale_sensitivity}.
The smoothing operator $\mathcal{S}$ uses a fixed,
normalized $5\times5$ Gaussian kernel with standard
deviation 1 independently on every channel, with
two-pixel zero padding.

Gaussian smoothing attenuates rapid spatial variations.
The structural path receives $\mathbf{L}_k^\ell$ at the
original feature resolution. Pooling and interpolation
produce a coarser reference $\overline{\mathbf{L}}_k^\ell$
used only to construct the residual. This residual captures
deviations from the reference, which may include object
boundaries, texture, and background detail.
The distinction between the two smoothed representations
is explicit in the following identities.
\begin{equation}
\mathbf{F}_k^\ell
=
\overline{\mathbf{L}}_k^\ell+\mathbf{H}_k^\ell,
\qquad
\mathbf{L}_k^\ell+\mathbf{H}_k^\ell-\mathbf{F}_k^\ell
=
\mathbf{L}_k^\ell-\overline{\mathbf{L}}_k^\ell.
\label{eq:exact_reconstruction}
\end{equation}
Thus, exact reconstruction pairs $\mathbf{H}_k^\ell$ with
$\overline{\mathbf{L}}_k^\ell$. The two inputs to ASDI,
$\mathbf{L}_k^\ell$ and $\mathbf{H}_k^\ell$, need not sum
to $\mathbf{F}_k^\ell$. We use \emph{structure} and
\emph{detail} to describe their processing roles.
The fixed decomposition guarantees neither semantic
separation nor disjoint frequency bands.

\subsection{Asymmetric Semantic--Detail Interaction}
\label{sec:asdi}

The asymmetry concerns which path receives the aligned context.
The semantic interaction operator $\Phi_{\mathrm{sem}}^\ell$
combines the smoothed feature $\mathbf{L}_k^\ell$ with
$\mathbf{C}_k^\ell$, while the local detail operator
$\Phi_{\mathrm{detail}}^\ell$ receives only the residual
$\mathbf{H}_k^\ell$. The two outputs form the enhanced patch feature.
\begin{align}
\mathbf{S}_k^\ell
&=\Phi_{\mathrm{sem}}^\ell
  (\mathbf{L}_k^\ell,\mathbf{C}_k^\ell),\qquad
\mathbf{D}_k^\ell
=\Phi_{\mathrm{detail}}^\ell(\mathbf{H}_k^\ell),
\label{eq:asymmetric_paths}\\
\widetilde{\mathbf{F}}_k^\ell
&=\mathcal{X}_\ell(\mathbf{F}_k^\ell,\mathbf{C}_k^\ell)
=\mathbf{S}_k^\ell+\mathbf{D}_k^\ell,
\quad \ell\in\{3,4\}.
\label{eq:crossfreq_overview}
\end{align}
Both $\mathbf{S}_k^\ell$ and $\mathbf{D}_k^\ell$ have shape
$d\times h_\ell\times w_\ell$, so their element-wise sum
preserves the input shape. Together with EFD, these two
operators define the mapping $\mathcal{X}_\ell$ in
Eq.~\ref{eq:conditioned_local_representation}.

For compactness, the following equations omit the patch
and level indices. Each level has its own parameters,
shared across patches. The operator $*$ denotes convolution,
$[\cdot,\cdot]$ denotes channel concatenation, and
$\sigma$ is the sigmoid function.

\paragraph{Context-conditioned structural path}
The projected structural input is
\begin{equation}
\mathbf{Z}_{\mathrm{str}}
=
\operatorname{SiLU}
\left(
\operatorname{GN}_{32}
\left(W_f*[\mathbf{L},\mathbf{C}]\right)
\right),
\label{eq:context_projection}
\end{equation}
where $W_f$ is a $1\times1$ convolution from $2d$ to $d$
channels and $\operatorname{GN}_{32}$ uses 32 groups.

Two parallel transformations of $\mathbf{Z}_{\mathrm{str}}$
yield the grouped and auxiliary features
\begin{equation}
\begin{aligned}
\mathbf{A}_{\mathrm{grp}}
&=
W_a*
\operatorname{LN}_{\mathrm{grp}}
(\mathbf{Z}_{\mathrm{str}}),\\
\mathbf{T}_{\mathrm{grp}}
&=
\operatorname{Shuffle}_{8}
\left(
\operatorname{Concat}_{j=1}^{8}
\left[
\operatorname{PW}_{j}
\left(
\operatorname{DW}_{3,j}
(\mathbf{A}_{\mathrm{grp},j})
\right)
\right]
\right),\\
\mathbf{T}_{\mathrm{aux}}
&=
\operatorname{PW}_{\mathrm{aux}}
\left(
\operatorname{DW}_{3,\mathrm{aux}}
\left(
\operatorname{LN}_{\mathrm{aux}}
(\mathbf{Z}_{\mathrm{str}})
\right)
\right),
\end{aligned}
\label{eq:structural_internal_features}
\end{equation}
where $W_a$ is a $d$-to-$d$ point-wise convolution,
$\mathbf{A}_{\mathrm{grp},j}$ is the $j$-th of eight
equal channel groups, and $\operatorname{DW}_{3}$
and $\operatorname{PW}$ denote depth-wise $3\times3$
and point-wise convolutions.
After concatenation, $\operatorname{Shuffle}_{8}$ reshapes
the channel axis into $8\times(d/8)$, transposes these two
axes, and flattens them to interleave channels from the
eight groups. The two layer normalizations
operate across channels
at each spatial location and have separate parameters.
All convolutions preserve spatial dimensions.

The structural output is
\begin{equation}
\mathbf{S}
=
\mathbf{T}_{\mathrm{grp}}
\odot
\mathbf{T}_{\mathrm{aux}}
\odot
\operatorname{SiLU}(\mathbf{T}_{\mathrm{aux}}).
\label{eq:semantic_interaction}
\end{equation}
The grouped convolutions process each channel group separately.
The auxiliary point-wise convolution mixes information across
all $d$ channels. Since $\operatorname{SiLU}(x)=x\sigma(x)$,
the auxiliary branch scales each grouped response by
$x^2\sigma(x)$, where $x$ is the corresponding entry of
$\mathbf{T}_{\mathrm{aux}}$. This factor is nonnegative
and can exceed one.

\paragraph{Local-detail path}
Local refinement first computes
\begin{equation}
\mathbf{Q}_{\mathrm{loc}}
=
\mathbf{H}+\phi_{\mathrm{loc}}(\mathbf{H}),
\qquad
\mathbf{M}_{\mathrm{abs}}
=
|\mathbf{Q}_{\mathrm{loc}}|,
\label{eq:local_detail_base}
\end{equation}
where $\phi_{\mathrm{loc}}$ consists of a depth-wise
$3\times3$ convolution, batch normalization (BN), SiLU, and a
point-wise convolution. The gates take the magnitude of the response as input,
while the refinement operator receives the signed response.

The channel gate is
\begin{equation}
A_c(\mathbf{M}_{\mathrm{abs}})
=
\sigma
\left(
W_2*
\operatorname{ReLU}
\left(
W_1*
\operatorname{GAP}(\mathbf{M}_{\mathrm{abs}})
\right)
\right),
\label{eq:channel_gate}
\end{equation}
where $\operatorname{GAP}$ averages over both spatial
dimensions. The $1\times1$ convolutions $W_1$ and $W_2$
reduce the channel dimension from $d$ to $d/16$ and
restore it to $d$, respectively. The resulting gate has
shape $d\times1\times1$.

For the spatial gate, let $\mathbf{M}_h$ and
$\mathbf{M}_w$ be the width-wise and height-wise
averages of $\mathbf{M}_{\mathrm{abs}}$, respectively.
They have shapes $d\times h$ and $d\times w$, where
$h=h_\ell$ and $w=w_\ell$.
For channel index $c$ and spatial indices $(v,u)$,
the axis gates and their spatial combination are
\begin{equation}
\begin{aligned}
\mathbf{a}_h
&=
\sigma\left(
\operatorname{GN}_h(\Psi(\mathbf{M}_h))
\right),\\
\mathbf{a}_w
&=
\sigma\left(
\operatorname{GN}_w(\Psi(\mathbf{M}_w))
\right),\\
A_s(\mathbf{M}_{\mathrm{abs}})[c,v,u]
&=
\mathbf{a}_h[c,v]\mathbf{a}_w[c,u].
\end{aligned}
\label{eq:spatial_gate}
\end{equation}
The operator $\Psi$ splits channels into four equal
groups, applies depth-wise one-dimensional convolutions
with kernel sizes $(3,5,7,9)$, and concatenates the
outputs. Its filtering parameters are shared between
the two axes, while $\operatorname{GN}_h$ and
$\operatorname{GN}_w$ use separate parameters and
four groups.

The detail output is
\begin{equation}
\mathbf{D}
=
\mathbf{Q}_{\mathrm{loc}}
+
\left(
A_c(\mathbf{M}_{\mathrm{abs}})
\odot
A_s(\mathbf{M}_{\mathrm{abs}})
\right)
\odot
\phi_{\mathrm{ref}}(\mathbf{Q}_{\mathrm{loc}}),
\label{eq:detail_refinement}
\end{equation}
where $\phi_{\mathrm{ref}}$ consists of three blocks, each
with a $1\times1$ convolution, batch normalization, and SiLU.
The channel gate is broadcast over the two spatial dimensions,
so $\mathbf{D}$ retains the shape $d\times h\times w$.

Tab.~\ref{tab:operator_ablation} compares the two operators
with simpler alternatives, including a control with similar
parameter capacity.

\paragraph{Conditional context dependence}
For fixed local features, decomposition settings,
model parameters, and normalization state, the detail
path has no direct dependence on the supplied global
context. For two contexts $\mathbf{C}$ and $\mathbf{C}'$,
\begin{equation}
\begin{aligned}
&\mathcal{X}(\mathbf{F},\mathbf{C}')
-\mathcal{X}(\mathbf{F},\mathbf{C})\\
&\qquad=
\Phi_{\mathrm{sem}}(\mathbf{L},\mathbf{C}')
-
\Phi_{\mathrm{sem}}(\mathbf{L},\mathbf{C}).
\end{aligned}
\label{eq:context_dependence}
\end{equation}
The detail term cancels because the local residual is the
same in both evaluations. When BN uses batch statistics,
we also hold the entire local batch fixed.
This identity describes the direct effect of varying context
at the block input. It places no constraint on the magnitude
of that effect. Scene information can still affect which
patches are selected, and the two paths are trained jointly.
Tab.~\ref{tab:three_component_ablation} compares this design
with conditioning both paths on the same context.

\subsection{Training Objective}
\label{sec:training_objective}

We train the query-based detector with detection and
routing losses~\citep{li2026uhrdetr}.
Let $\mathcal{T}$ index the supervised prediction groups,
including final and intermediate decoder predictions,
encoder predictions, and denoising predictions.
Regular predictions use Hungarian matching,
whereas denoising predictions use their known target
assignments. The detection objective is
\begin{equation}
\mathcal{L}_{\mathrm{det}}
=
\sum_{\nu\in\mathcal{T}}
\left(
\mathcal{L}_{\mathrm{VFL}}^{(\nu)}
+
5\mathcal{L}_{1}^{(\nu)}
+
2\mathcal{L}_{\mathrm{GIoU}}^{(\nu)}
\right),
\label{eq:detection_objective}
\end{equation}
where the three terms correspond to Varifocal classification,
$L_1$ box regression, and generalized IoU, respectively.
Let $\mathcal{B}$ denote the set of valid ground-truth boxes
in the image before patch selection, and let $|\cdot|$ denote
area. For detection supervision, we retain a box
$B\in\mathcal{B}$ if
$\max_{1\leq k\leq K}|B\cap\mathbf{b}_k|/|B|\geq 0.5$,
where $\mathbf{b}_k$ also denotes the window region.
This criterion evaluates coverage by a single window.
The encoder box regression head is frozen, and the selected
encoder box coordinates are detached before loss computation.
The decoder box regression heads remain trainable.

The routing objective consists of a gain-map loss
$\mathcal{L}_{\mathrm{map}}$ and a local peak margin
loss $\mathcal{L}_{\mathrm{LPM}}$.
Routing supervision uses all boxes in $\mathcal{B}$ before
the detection coverage filter is applied.
For a candidate window $w$, we compute the routing target from
the fraction of each box covered by $w$,
\begin{equation}
q(w)=\sum_{B\in\mathcal{B}}\frac{|B\cap w|}{|B|},
\qquad t(w)=\sqrt{q(w)},
\label{eq:sac_routing_target}
\end{equation}
where each fully covered object
contributes one unit to $q(w)$ regardless of its size.
For $\mathcal{L}_{\mathrm{map}}$, we clip $t(w)$ at
$6-10^{-6}$ and apply distribution focal loss over the
seven gain bins. The predicted gain is the expectation
over these bins on the square-root scale.

For the local peak margin loss, we compare the unclipped
targets in four directions using one-cell circular shifts
of the gain map. For each direction, we retain pairs
$(w,w')$ satisfying $t(w)\geq 1$ and $t(w)>t(w')$.
Let $\hat{g}(w)$ denote the predicted gain at $w$.
The loss for an eligible pair is
$\max\{0,0.01+\hat{g}(w')-\hat{g}(w)\}$.
We first average over pairs within each direction and
then over directions with eligible pairs.
The result is zero if no pair qualifies.
We include the weight of 10 in $\mathcal{L}_{\mathrm{LPM}}$.
The total objective is
\begin{equation}
\mathcal{L}_{\mathrm{total}}
=
\mathcal{L}_{\mathrm{det}}
+
\mathcal{L}_{\mathrm{map}}
+
\mathcal{L}_{\mathrm{LPM}}.
\label{eq:total_objective}
\end{equation}

SACM and EFD introduce no trainable parameters.
We optimize ASDI jointly with the detector without an
additional loss on the SAC-UHR block. Gradients from the
detection loss can reach the global encoder through the
sampled context for fixed windows. They do not propagate
through the discrete window selection step.
Algorithm~\ref{alg:crossfreq} lists the operations for each
patch. The implementation processes patches in batches.

% =========================================================
% Forward algorithm
% =========================================================
\begin{algorithm}[t]
\caption{Forward pass of SAC-UHR}
\label{alg:crossfreq}
\begin{algorithmic}[1]

\Require Preprocessed image $\mathbf{I}$ and valid
region $\Omega_I$, patch budget $K$, and reconstruction scale $r$
\Ensure Detections $\widehat{\mathcal{Y}}$ in the coordinate
frame of $\mathbf{I}$

\State $\mathbf{I}_g
\gets\operatorname{Down}_4(\mathbf{I})$
\State $\{\mathbf{G}^{\ell}\}_{\ell\in\Lambda}
\gets E_g(\mathbf{I}_g)$
\State $\mathbf{R}_{\mathrm{gain}}
\gets\mathcal{H}_{\mathrm{gain}}(\mathbf{G}^{5})$
\State $\mathcal{W}_K
\gets\mathcal{Q}_{\mathrm{route}}
       (\mathbf{R}_{\mathrm{gain}},K)$

\For{each window $\mathbf{b}_k$ in $\mathcal{W}_K$}
\State $\mathbf{I}_k
\gets\operatorname{CropPad}(\mathbf{I},\mathbf{b}_k)$
\State $\{\mathbf{F}_k^\ell\}_{\ell\in\Lambda}
\gets E_{\mathrm{loc}}(\mathbf{I}_k)$

\For{$\ell\in\{3,4\}$}
\State $\mathbf{C}_k^\ell
\gets\mathcal{M}_\ell
               (\mathbf{G}^{\ell},\mathbf{b}_k)$
\State $\mathbf{L}_k^\ell
\gets\mathcal{S}(\mathbf{F}_k^\ell)$
\State $\overline{\mathbf{L}}_k^\ell
\gets\mathcal{U}_r
               (\mathcal{A}_r(\mathbf{L}_k^\ell))$
\State $\mathbf{H}_k^\ell
\gets\mathbf{F}_k^\ell-\overline{\mathbf{L}}_k^\ell$
\State $\widetilde{\mathbf{F}}_k^\ell
\gets
\Phi_{\mathrm{sem}}^\ell
               (\mathbf{L}_k^\ell,\mathbf{C}_k^\ell)
+
\Phi_{\mathrm{detail}}^\ell
               (\mathbf{H}_k^\ell)$
\EndFor

\State $\widetilde{\mathbf{F}}_k^5
\gets\mathbf{F}_k^5$
\EndFor

\State $\mathbf{Z}_{\mathrm{enc}}
\gets E_{\mathrm{ms}}
       (\{\widetilde{\mathbf{F}}_k^\ell\}
_{k=1,\ldots,K;\,\ell\in\Lambda})$
\State $\widehat{\mathcal{Y}}
\gets D_{\mathrm{gl}}
       (\mathbf{Z}_{\mathrm{enc}},\mathbf{G}^{5},\mathcal{W}_K,
\mathbf{R}_{\mathrm{gain}})$
\State \Return $\widehat{\mathcal{Y}}$

\end{algorithmic}
\end{algorithm}

\begin{figure*}[!htb]
\centering
\includegraphics[width=\textwidth]{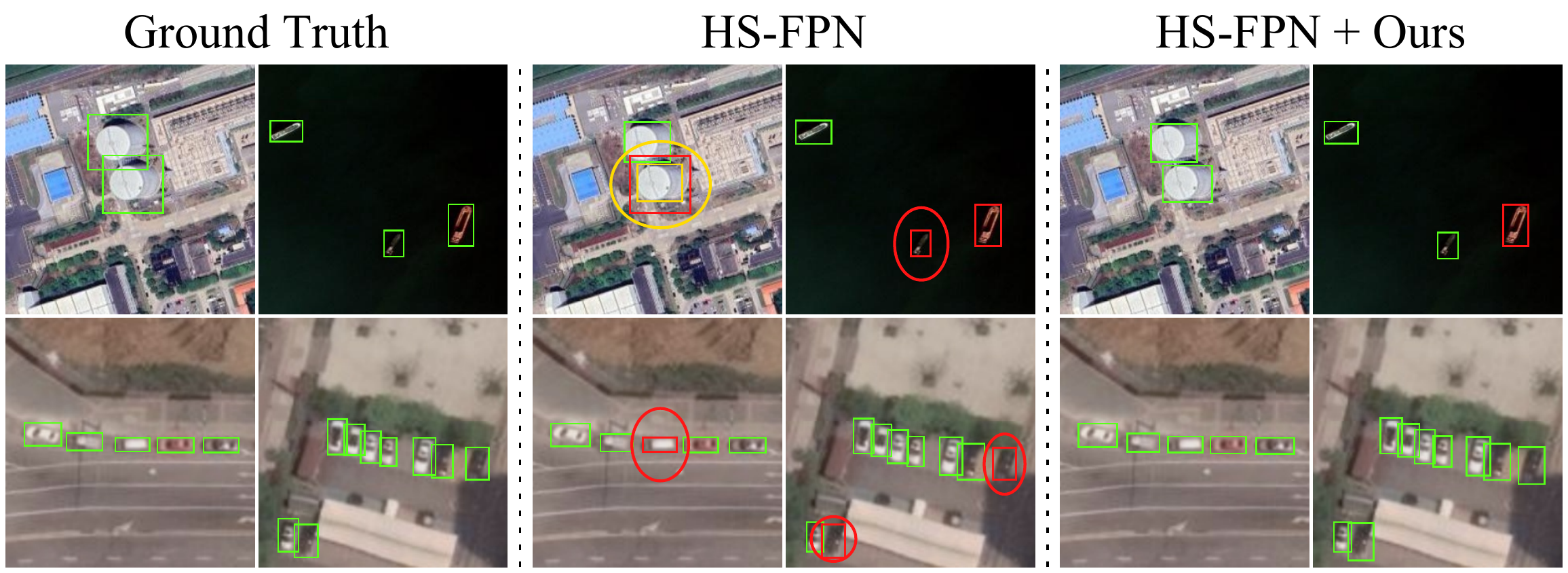}
\caption{
Qualitative comparison of HS-FPN with and without the proposed
SAC-UHR block on the STAR validation set.
From left to right, the three groups show ground truth,
HS-FPN, and HS-FPN enhanced with our method.
Green, red, and yellow boxes indicate ground-truth or correctly
detected objects, missed detections, and false positives,
respectively.
Ellipses highlight representative detection errors.
}
\label{fig:hsfpn_extension_visualization}
\end{figure*}

\begin{table}[!htb]
\centering
\caption{Dataset splits after preparation. Overlapping STAR crops
can contain the same object more than once.}
\label{tab:benchmark_preparation}
\small
\setlength{\tabcolsep}{5pt}
\renewcommand{\arraystretch}{1.12}
\resizebox{0.55\linewidth}{!}{
\begin{tabular}{@{}llrrc@{}}
\toprule
\textbf{Dataset}
& \textbf{Split}
& \textbf{Images}
& \textbf{Boxes}
& \textbf{Image size} \\
\midrule

SODA-A & Train & 1,067 & 344,228 & $9600\times9600$ \\
       & Val   &   576 & 231,439 & $9600\times9600$ \\
       & Test  &   870 & 296,402 & $9600\times9600$ \\

\midrule

STAR   & Train & 839 & 114,616 & $8192\times8192$ \\
       & Val   & 362 &  36,805 & $8192\times8192$ \\
       & Test  & 263 &  26,550 & $8192\times8192$ \\

\bottomrule
\end{tabular}
}
\end{table}

\begin{table}[t]
\centering
\caption{
Component ablations on SODA-A.
The local substitute replaces global context only within
the SAC block.
Symmetric conditioning uses global context in both paths.
Baseline and full-model detection scores follow
Tab.~\ref{tab:sodaa_main_results}.
}
\label{tab:three_component_ablation}
\scriptsize
\setlength{\tabcolsep}{3pt}
\renewcommand{\arraystretch}{1.15}
\resizebox{0.55\linewidth}{!}{
\begin{tabular}{@{}lccccc@{}}
\toprule
\textbf{Variant}
& \textbf{Params (M)}
& $\mathrm{AP}_{50}$
& $\mathrm{AP}_{50}^{\mathrm{S}}$
& $\mathrm{AP}_{50}^{\mathrm{M}}$
& $\mathrm{AP}_{50}^{\mathrm{L}}$ \\
\midrule

Baseline (w/o SAC block)
& 56.45 & 53.0 & 30.8 & 59.6 & 41.0 \\

w/o EFD
& 57.56 & 55.1 & \textbf{31.4} & 61.8 & 45.7 \\

w/o global context
& 57.56 & 54.7 & 30.3 & 61.4 & 46.4 \\

Symmetric conditioning
& 57.56 & 54.8 & 30.7 & 61.8 & 45.6 \\

\rowcolor{gray!15}
\textbf{Full SAC-UHR}
& 57.56 & \textbf{56.7} & 31.2
& \textbf{62.9} & \textbf{53.5} \\

\bottomrule
\end{tabular}
}
\end{table}

\begin{table}[t]
\centering
\caption{Effect of changing context at inference on SODA-A.
All variants use the same checkpoint trained with aligned context.}
\label{tab:sacm_controlled_mapping}
\scriptsize
\setlength{\tabcolsep}{4.5pt}
\renewcommand{\arraystretch}{1.15}
\resizebox{0.55\linewidth}{!}{
\begin{tabular}{@{}lcccc@{}}
\toprule
\textbf{Context mapping}
& $\mathbf{AP}_{50}$
& $\mathbf{AP}_{50}^{\mathrm{S}}$
& $\mathbf{AP}_{50}^{\mathrm{M}}$
& $\mathbf{AP}_{50}^{\mathrm{L}}$ \\
\midrule

Spatially averaged
& 54.58 & 30.63 & 61.37 & 52.44 \\

Spatially shifted
& 54.43 & 30.18 & 61.29 & 50.42 \\

\rowcolor{gray!15}
Spatially aligned
& \textbf{56.74} & \textbf{31.16}
& \textbf{62.91} & \textbf{53.51} \\

\bottomrule
\end{tabular}
}
\end{table}

\begin{table*}[tp]
\centering
\caption{
Effect of patch budgets on SODA-A using $512\times512$ patches.
$\Delta$ denotes the $\mathrm{AP}_{50}$ improvement of SAC-UHR
over UHR-DETR at the same patch budget $K$.
Size-specific scores, two-GPU inference latency, and peak
memory per GPU are reported for SAC-UHR.
Gray highlights the default configuration.
}
\label{tab:patch_budget_sensitivity}
\scriptsize
\setlength{\tabcolsep}{3.2pt}
\renewcommand{\arraystretch}{1.10}

\resizebox{0.65\linewidth}{!}{%
\begin{tabular}{@{}ccccccccc@{}}
\toprule
$\mathbf{K}$
& \shortstack{\textbf{UHR-DETR}\\$\mathbf{AP}_{50}$}
& \shortstack{\textbf{SAC-UHR}\\$\mathbf{AP}_{50}$}
& $\Delta\mathrm{AP}_{50}$
& $\mathbf{AP}_{50}^{\mathrm{S}}$
& $\mathbf{AP}_{50}^{\mathrm{M}}$
& $\mathbf{AP}_{50}^{\mathrm{L}}$
& \shortstack{\textbf{Latency}\\\textbf{(s/image)}}
& \shortstack{\textbf{Memory}\\\textbf{(GB/GPU)}} \\
\midrule

40
& 49.3 & 50.8 & +1.5
& 29.1 & 55.9 & 45.8
& 0.292 & 6.60 \\

60
& 52.6 & 54.1 & +1.5
& 30.7 & 60.6 & 49.4
& 0.344 & 7.85 \\

\rowcolor{gray!15}
80
& 53.0 & 56.7 & \textbf{+3.7}
& \textbf{31.2} & 62.9 & 53.5
& 0.406 & 8.70 \\

100
& \textbf{54.6} & \textbf{56.9} & +2.3
& \textbf{31.2} & \textbf{63.4} & \textbf{56.1}
& 0.476 & 10.42 \\

\bottomrule
\end{tabular}%
}
\end{table*}

\section{Experiments}
\label{sec:experiments}

\subsection{Experimental Setup}
\label{sec:experimental_setup}

We evaluate SAC-UHR on two remote sensing benchmarks,
SODA-A~\citep{cheng2022towards} and STAR~\citep{star}.
For SODA-A, images are prepared on a $9600\times9600$
canvas, while STAR images are partitioned into overlapping
$8192\times8192$ crops. Both datasets are evaluated using
horizontal bounding boxes (HBBs).
Tab.~\ref{tab:benchmark_preparation} summarizes the
dataset splits, image resolutions, and annotation statistics
after preprocessing.

SAC-UHR employs ResNet-18 as the global backbone and
ResNet-50 as the local backbone. The global branch processes
a scene-level observation downsampled by a factor of four
along each spatial dimension, while the local branch
processes selected $512\times512$ patches at their original
input resolution. Unless otherwise specified, the patch
budget is set to $K=80$ for SODA-A and $K=40$ for STAR.

Predictions from all selected patches are mapped back to
the coordinate system of each prepared image and evaluated
jointly. The main evaluation metric is category-averaged
$\mathrm{AP}_{50}$ (mAP). We additionally report
size-specific detection accuracy for small, medium, and
large objects, along with full-image inference latency
and peak GPU memory.

We compare complete detection systems on both datasets
and conduct controlled ablation studies on SODA-A to
investigate the contributions of individual components,
interaction operators, and context-conditioning strategies.
Unless otherwise specified, these ablations use the same
patch size and patch budget. Additional experiments examine
the effects of varying patch budgets and spatial resolutions,
as well as the extensibility of the proposed block to
a two-stage detection architecture.

\label{sec:patch_size_ablation}
For the patch-size comparisons in
Tabs.~\ref{tab:patch_size_comparison} and~\ref{tab:patch_size_ablation},
we train for six epochs and adjust $K$ to keep the total number
of local input pixels per image fixed.

\begin{table*}[tp]
\centering
\caption{Patch size on SODA-A under a fixed local-pixel budget
and six training epochs. AP and size-specific AP average over
IoU thresholds from 0.50 to 0.95.}
\label{tab:patch_size_ablation}
\scriptsize
\setlength{\tabcolsep}{4.2pt}
\renewcommand{\arraystretch}{1.10}

\resizebox{0.65\linewidth}{!}{%
\begin{tabular}{@{}ccccccccc@{}}
\toprule
\textbf{Patch size}
& \textbf{$K$}
& $\mathbf{AP}_{50}$
& \textbf{AP}
& $\mathbf{AP}_{75}$
& $\mathbf{AP}_{S}$
& $\mathbf{AP}_{M}$
& $\mathbf{AP}_{L}$
& \textbf{AR} \\
\midrule

$256\times256$
& 160
& 50.69 & 25.70 & \textbf{23.30}
& 13.81 & 30.34 & 22.71 & 41.10 \\

$512\times512$
& 40
& 50.77 & 25.81 & 23.13
& 13.57 & 30.60 & \textbf{22.93} & 40.50 \\

$1024\times1024$
& 10
& \textbf{52.72} & \textbf{26.39} & 23.19
& \textbf{13.93} & \textbf{31.31} & 22.04
& \textbf{41.50} \\

\bottomrule
\end{tabular}%
}
\end{table*}

\label{sec:memory_scaling}
Tab.~\ref{tab:memory_scaling} reports peak memory during
training at different image resolutions. We report this
separately from peak memory during inference.

\begin{table*}[tp]
\centering
\caption{Peak training memory (GiB) on SODA-A.
OOM indicates insufficient GPU memory.}
\label{tab:memory_scaling}
\scriptsize
\setlength{\tabcolsep}{3.0pt}
\renewcommand{\arraystretch}{1.10}

\resizebox{0.65\linewidth}{!}{%
\begin{tabular}{@{}lccccccccc@{}}
\toprule
\textbf{Method}
& \textbf{512}
& \textbf{1K}
& \textbf{2K}
& \textbf{3K}
& \textbf{4K}
& \textbf{5K}
& \textbf{6K}
& \textbf{7K}
& \textbf{8K} \\
\midrule

FCOS
& 0.81 & 2.29 & 8.22 & 21.34 & 37.67
& OOM & OOM & OOM & OOM \\

RT-DETR
& 3.14 & 4.10 & 8.45 & 17.54 & 41.57
& OOM & OOM & OOM & OOM \\

UHR-DETR
& 17.69 & 16.73 & 16.35 & 17.42 & 17.94
& 17.77 & 17.87 & 17.90 & 18.02 \\

\rowcolor{gray!15}
SAC-UHR
& 17.28 & 17.29 & 17.34 & 17.41 & 17.52
& 17.66 & 17.84 & 18.04 & 18.28 \\

\bottomrule
\end{tabular}%
}
\end{table*}

\subsection{Main Results}
\label{sec:main_results}

Tabs.~\ref{tab:star_main_results} and~\ref{tab:soda_comparison_merged}
compare SAC-UHR with UHR-DETR~\citep{li2026uhrdetr} and other
detectors. SAC-UHR improves $\mathrm{AP}_{50}$ over UHR-DETR
by 1.89 points on STAR and 3.7 points on SODA-A. The gains
extend to all three object sizes on both datasets. On SODA-A,
large objects benefit most. On STAR, the gains are more evenly
distributed across sizes, with notable improvements for cars
and tanks.
Fig.~\ref{fig:full_scene_qualitative_comparison} compares
the detections of UHR-DETR, CEASC, and SAC-UHR in three
regions of the same STAR image.
\label{sec:full_scene_qualitative}

\label{sec:generalization}
We also integrate the SAC block into Cascade R-CNN~\citep{cai2018cascade}
with HS-FPN~\citep{shi2025hsfpn}. We apply the block before
pyramid fusion and retain the proposal network and detection
heads. Compared with HS-FPN under the same window strategy,
SAC-UHR@1 improves $\mathrm{AP}_{50}$ with exhaustive sliding
windows by 0.88 points on STAR and approximately 0.45 points
on SODA-A. With sparse patch selection, SAC-UHR@2 improves
$\mathrm{AP}_{50}$ by 1.37 and 0.64 points, respectively.
On both datasets, sparse selection reduces inference time
relative to exhaustive sliding windows at the cost of lower
accuracy. Fig.~\ref{fig:hsfpn_extension_visualization}
compares HS-FPN detections with and without the SAC block
on STAR.

\subsection{Ablation Studies}
\label{sec:ablation_studies}

Tab.~\ref{tab:three_component_ablation} examines the
contributions of the individual components under a matched
patch budget on SODA-A. Incorporating the complete SAC block
improves $\mathrm{AP}_{50}$ by 3.7 points over the baseline.
Replacing global context with smoothed local features only
within the SAC block reduces accuracy across all three object
sizes, with the largest drop for large objects. This variant
still uses global features for patch selection and decoding,
isolating their contribution to local feature construction.

With spatial context mapping and feature decomposition
held fixed, conditioning only the structural path improves
$\mathrm{AP}_{50}$ by 1.9 points over symmetric conditioning.
The largest gap occurs for large objects, for which the
score rises from 45.6 to 53.5. The corresponding gains are
smaller for small and medium objects.
The complete block achieves the highest overall accuracy
among the component variants, although removing EFD yields
slightly higher small-object $\mathrm{AP}_{50}$.

Tab.~\ref{tab:operator_ablation} further investigates the
design of the semantic interaction and detail refinement
operators. Both proposed operators improve detection accuracy
over their conventional counterparts, with detail refinement
providing a larger improvement for small objects.
Their combination also outperforms the capacity-matched
convolutional alternative, supporting the effectiveness
of the proposed operator designs.
Fig.~\ref{fig:representation_evidence}(b) further illustrates
the importance of explicit feature decomposition and
learnable detail refinement.

Tab.~\ref{tab:aggregation_placement} evaluates the influence
of introducing scene context at different stages of feature
aggregation. Pre-aggregation conditioning achieves higher
detection accuracy than post-aggregation conditioning across
all three object sizes, with the largest improvement observed
for large objects. These results support incorporating
scene context into local representations before cross-scale
feature fusion.

We further examine the influence of spatial correspondence.
As shown in Fig.~\ref{fig:representation_evidence}(a) and
Tab.~\ref{tab:sacm_controlled_mapping}, replacing aligned
context with spatially averaged or shifted context at
inference reduces the accuracy of a model trained with
spatial alignment.
Tab.~\ref{tab:alignment_operator_ablation} shows that the
proposed operators consistently outperform conventional
operators across all three context mapping strategies.
When each configuration is trained independently, alignment
yields the highest $\mathrm{AP}_{50}$ with the proposed
operators. With simple operators, a fixed shift scores
slightly higher than alignment. The benefit of alignment
therefore depends on how the interaction operators use
the sampled context.

Tabs.~\ref{tab:efd_scale_sensitivity}
and~\ref{tab:crossfreq_placement} examine the reconstruction
scale and the pyramid levels at which we apply the SAC block.
We use $r=2$ by default because it gives the highest
$\mathrm{AP}_{50}$, our primary metric, both overall and
for large objects. The larger scale $r=4$ gives the highest
AP averaged over IoU thresholds. Applying the block at both
$P_3$ and $P_4$ improves overall $\mathrm{AP}_{50}$ and
$\mathrm{AP}_{75}$ over using $P_4$ alone. Large objects
benefit most, while small-object $\mathrm{AP}_{50}$ decreases
slightly.

\subsection{Patch Selection and Efficiency}
\label{sec:patch_budget_and_size}

Fig.~\ref{fig:routing_coverage_analysis} shows how much
of each annotated object the selected patches cover on the
SODA-A and STAR validation sets. Coverage rises rapidly at
first, and each additional patch contributes less on average.
The common budget of $K=80$ in the coverage analysis allows
comparison across datasets. For detection on STAR, we use
$K=40$ by default.

Tab.~\ref{tab:patch_budget_sensitivity} shows that SAC-UHR
outperforms UHR-DETR at every matched patch budget on SODA-A.
Increasing $K$ from 80 to 100 improves overall $\mathrm{AP}_{50}$
by 0.2 points and leaves small-object $\mathrm{AP}_{50}$
unchanged at the reported precision. Both latency and peak
memory per GPU increase in this two-GPU evaluation. We therefore
use $K=80$ as the default budget on SODA-A.

At a fixed local-pixel budget, increasing the patch size from
$512\times512$ to $1024\times1024$ improves $\mathrm{AP}_{50}$
for both detectors, while the advantage of SAC-UHR narrows
from 1.47 to 0.92 points (see Tab~\ref{tab:patch_size_comparison}).
For SAC-UHR, the largest patches yield the highest overall AP,
whereas $512\times512$ patches yield the highest large-object
AP (see Tab.~\ref{tab:patch_size_ablation}).

During training, both sparse detectors process images up to
8K with little change in peak memory across resolutions
(see Tab.~\ref{tab:memory_scaling}). FCOS and RT-DETR exceed
the available memory at 5K and above in this setting.

\subsection{Qualitative Analysis}
\label{sec:qualitative_analysis}

Fig.~\ref{fig:sac_feature_visualization} illustrates the
intermediate feature responses of the SAC-UHR block in the
HS-FPN extension. The context-conditioned structural features
exhibit broad spatial variations, while the raw detail
residuals highlight localized responses around vehicles.
These visualizations illustrate the complementary roles
of the structural and detail representations.

Fig.~\ref{fig:sac_ablation_visualization} compares four regions
from two STAR validation images using the same HS-FPN extension
checkpoint for all inference-time interventions. At each location,
we compute the root mean square of the feature values across
channels. Within each region, we measure the target--background
contrast-to-noise ratio as
$\mathrm{CNR}=(\mu_{\mathrm{t}}-\mu_{\mathrm{b}})/\sigma_{\mathrm{b}}$.
Here $\mu_{\mathrm{t}}$ is the mean response inside annotated
boxes. We compute the background mean $\mu_{\mathrm{b}}$ and
standard deviation $\sigma_{\mathrm{b}}$ outside all boxes
expanded by eight input pixels on each side.
The full block yields the highest CNR among the displayed
variants in all four regions. This comparison measures feature
contrast. Tab.~\ref{tab:three_component_ablation} evaluates
detection accuracy on SODA-A.

Fig.~\ref{fig:qualitative_ablation} presents qualitative
detection results on SODA-A. In densely packed and cluttered
scenes, SAC-UHR recovers several objects missed by the
ablated variants, illustrating the effectiveness of the
proposed context-conditioning mechanism in challenging
detection scenarios.

\section{Conclusion}
\label{sec:conclusion}
\vspace{-0.3em}

In this work, we propose SAC-UHR, a simple and effective
framework for ultra-high-resolution object detection that
addresses the pre-aggregation representation bottleneck
in sparse global--local detection.
By integrating spatially aligned context mapping, explicit
frequency decomposition, and asymmetric semantic--detail
interaction, SAC-UHR conditions local structural features
on global context while independently refining fine-grained
details before multi-scale aggregation.
Experiments on SODA-A and STAR demonstrate improved
detection accuracy over the sparse global--local baseline.
Controlled ablations further support the effectiveness of
global context integration and asymmetric conditioning.
Additional experiments with Cascade R-CNN and HS-FPN
demonstrate the extensibility of the proposed mechanism
across detection architectures and patch-processing
strategies.

% =========================================================
% Appendix
% Remove these two lines if no appendix is included.
% =========================================================
% \appendix
% \input{Sec/sup}

% =========================================================
% References
% =========================================================
\bibliographystyle{elsarticle-num}
\bibliography{references}

@article{cheng2022towards,
  author       = {Gong Cheng and
                  Xiang Yuan and
                  Xiwen Yao and
                  Kebing Yan and
                  Qinghua Zeng and
                  Xingxing Xie and
                  Junwei Han},
  title        = {Towards Large-Scale Small Object Detection: Survey and Benchmarks},
  journal      = {{IEEE} Trans. Pattern Anal. Mach. Intell.},
  volume       = {45},
  number       = {11},
  pages        = {13467--13488},
  year         = {2023},
}

@inproceedings{gao2018dynamic,
  author       = {Mingfei Gao and
                  Ruichi Yu and
                  Ang Li and
                  Vlad I. Morariu and
                  Larry S. Davis},
  title        = {Dynamic Zoom-In Network for Fast Object Detection in Large Images},
  booktitle    = {2018 {IEEE} Conference on Computer Vision and Pattern Recognition,
                  {CVPR} 2018, Salt Lake City, UT, USA, June 18-22, 2018},
  pages        = {6926--6935},
  publisher    = {Computer Vision Foundation / {IEEE} Computer Society},
  year         = {2018},
}

@inproceedings{yang2019clustered,
  author       = {Fan Yang and
                  Heng Fan and
                  Peng Chu and
                  Erik Blasch and
                  Haibin Ling},
  title        = {Clustered Object Detection in Aerial Images},
  booktitle    = {2019 {IEEE/CVF} International Conference on Computer Vision, {ICCV}
                  2019, Seoul, Korea (South), October 27 - November 2, 2019},
  pages        = {8310--8319},
  publisher    = {{IEEE}},
  year         = {2019},

}

@article{li2026uhrdetr,
  author       = {Jingfang Li and
                  Haoran Zhu and
                  Wen Yang and
                  Jinrui Zhang and
                  Fang Xu and
                  Haijian Zhang and
                  Gui{-}Song Xia},
  title        = {{UHR-DETR:} Efficient End-to-End Small Object Detection for Ultra-High-Resolution
                  Remote Sensing Imagery},
  journal      = {CoRR},
  volume       = {abs/2604.21435},
  year         = {2026},

}

@inproceedings{wavemamba,
  author       = {Haodong Zhu and
                  Wenhao Dong and
                  Linlin Yang and
                  Hong Li and
                  Yuguang Yang and
                  Yangyang Ren and
                  Qingcheng Zhu and
                  Zichao Feng and
                  Changbai Li and
                  Shaohui Lin and
                  Runqi Wang and
                  Xiaoyan Luo and
                  Baochang Zhang},
  title        = {WaveMamba: Wavelet-Driven Mamba Fusion for RGB-Infrared Object Detection},
  booktitle    = {{IEEE/CVF} International Conference on Computer Vision, {ICCV} 2025,
                  Honolulu, HI, USA, October 19-25, 2025},
  pages        = {11219--11229},
  publisher    = {{IEEE}},
  year         = {2025},
}

@inproceedings{DOTA,
  author       = {Gui{-}Song Xia and
                  Xiang Bai and
                  Jian Ding and
                  Zhen Zhu and
                  Serge J. Belongie and
                  Jiebo Luo and
                  Mihai Datcu and
                  Marcello Pelillo and
                  Liangpei Zhang},
  title        = {{DOTA:} {A} Large-Scale Dataset for Object Detection in Aerial Images},
  booktitle    = {2018 {IEEE} Conference on Computer Vision and Pattern Recognition,
                  {CVPR} 2018, Salt Lake City, UT, USA, June 18-22, 2018},
  pages        = {3974--3983},
  publisher    = {Computer Vision Foundation / {IEEE} Computer Society},
  year         = {2018},

}

@inproceedings{QueryDet,
  author       = {Chenhongyi Yang and
                  Zehao Huang and
                  Naiyan Wang},
  title        = {QueryDet: Cascaded Sparse Query for Accelerating High-Resolution Small
                  Object Detection},
  booktitle    = {{IEEE/CVF} Conference on Computer Vision and Pattern Recognition,
                  {CVPR} 2022, New Orleans, LA, USA, June 18-24, 2022},
  pages        = {13658--13667},
  publisher    = {{IEEE}},
  year         = {2022},

}

@inproceedings{SparseFormer,
  author       = {Wenxi Li and
                  Yuchen Guo and
                  Jilai Zheng and
                  Haozhe Lin and
                  Chao Ma and
                  Lu Fang and
                  Xiaokang Yang},
  editor       = {Jianfei Cai and
                  Mohan S. Kankanhalli and
                  Balakrishnan Prabhakaran and
                  Susanne Boll and
                  Ramanathan Subramanian and
                  Liang Zheng and
                  Vivek K. Singh and
                  Pablo C{\'{e}}sar and
                  Lexing Xie and
                  Dong Xu},
  title        = {SparseFormer: Detecting Objects in {HRW} Shots via Sparse Vision Transformer},
  booktitle    = {Proceedings of the 32nd {ACM} International Conference on Multimedia,
                  {MM} 2024, Melbourne, VIC, Australia, 28 October 2024 - 1 November
                  2024},
  pages        = {4851--4860},
  publisher    = {{ACM}},
  year         = {2024},
}

@inproceedings{liu2018sin,
  author       = {Yong Liu and
                  Ruiping Wang and
                  Shiguang Shan and
                  Xilin Chen},
  title        = {Structure Inference Net: Object Detection Using Scene-Level Context
                  and Instance-Level Relationships},
  booktitle    = {2018 {IEEE} Conference on Computer Vision and Pattern Recognition,
                  {CVPR} 2018, Salt Lake City, UT, USA, June 18-22, 2018},
  pages        = {6985--6994},
  publisher    = {Computer Vision Foundation / {IEEE} Computer Society},
  year         = {2018},

}

@inproceedings{chen2019octconv,
  author       = {Yunpeng Chen and
                  Haoqi Fan and
                  Bing Xu and
                  Zhicheng Yan and
                  Yannis Kalantidis and
                  Marcus Rohrbach and
                  Shuicheng Yan and
                  Jiashi Feng},
  title        = {Drop an Octave: Reducing Spatial Redundancy in Convolutional Neural
                  Networks With Octave Convolution},
  booktitle    = {2019 {IEEE/CVF} International Conference on Computer Vision, {ICCV}
                  2019, Seoul, Korea (South), October 27 - November 2, 2019},
  pages        = {3434--3443},
  publisher    = {{IEEE}},
  year         = {2019},
}

@inproceedings{qin2021fcanet,
  author       = {Zequn Qin and
                  Pengyi Zhang and
                  Fei Wu and
                  Xi Li},
  title        = {FcaNet: Frequency Channel Attention Networks},
  booktitle    = {2021 {IEEE/CVF} International Conference on Computer Vision, {ICCV}
                  2021, Montreal, QC, Canada, October 10-17, 2021},
  pages        = {763--772},
  publisher    = {{IEEE}},
  year         = {2021},

}

@inproceedings{chen2024fadc,
  author       = {Linwei Chen and
                  Lin Gu and
                  Dezhi Zheng and
                  Ying Fu},
  title        = {Frequency-Adaptive Dilated Convolution for Semantic Segmentation},
  booktitle    = {{IEEE/CVF} Conference on Computer Vision and Pattern Recognition,
                  {CVPR} 2024, Seattle, WA, USA, June 16-22, 2024},
  pages        = {3414--3425},
  publisher    = {{IEEE}},
  year         = {2024},
}

@article{chen2024freqfusion,
  author       = {Linwei Chen and
                  Ying Fu and
                  Lin Gu and
                  Chenggang Yan and
                  Tatsuya Harada and
                  Gao Huang},
  title        = {Frequency-Aware Feature Fusion for Dense Image Prediction},
  journal      = {{IEEE} Trans. Pattern Anal. Mach. Intell.},
  volume       = {46},
  number       = {12},
  pages        = {10763--10780},
  year         = {2024},
}

@inproceedings{sun2025set,
  author       = {Huixin Sun and
                  Runqi Wang and
                  Yanjing Li and
                  Linlin Yang and
                  Shaohui Lin and
                  Xianbin Cao and
                  Baochang Zhang},
  title        = {{SET:} Spectral Enhancement for Tiny Object Detection},
  booktitle    = {{IEEE/CVF} Conference on Computer Vision and Pattern Recognition,
                  {CVPR} 2025, Nashville, TN, USA, June 11-15, 2025},
  pages        = {4713--4723},
  publisher    = {Computer Vision Foundation / {IEEE}},
  year         = {2025},

}

@article{chen2026f2net,
  author       = {Hengzhi Chen and
                  Liqian Feng and
                  Wenhua Wu and
                  Xiaogang Zhu and
                  Shawn Leo and
                  Kun Hu},
  title        = {F2Net: {A} Frequency-Fused Network for Ultra-High Resolution Remote
                  Sensing Segmentation},
  journal      = {CoRR},
  volume       = {abs/2506.07847},
  year         = {2025},
}

@article{star,
  author       = {Yansheng Li and
                  Linlin Wang and
                  Tingzhu Wang and
                  Xue Yang and
                  Junwei Luo and
                  Qi Wang and
                  Youming Deng and
                  Wenbin Wang and
                  Xian Sun and
                  Haifeng Li and
                  Bo Dang and
                  Yongjun Zhang and
                  Yi Yu and
                  Junchi Yan},
  title        = {{STAR:} {A} First-Ever Dataset and a Large-Scale Benchmark for Scene
                  Graph Generation in Large-Size Satellite Imagery},
  journal      = {{IEEE} Trans. Pattern Anal. Mach. Intell.},
  volume       = {47},
  number       = {3},
  pages        = {1832--1849},
  year         = {2025},

}

@inproceedings{chen2019glnet,
  author       = {Wuyang Chen and
                  Ziyu Jiang and
                  Zhangyang Wang and
                  Kexin Cui and
                  Xiaoning Qian},
  title        = {Collaborative Global-Local Networks for Memory-Efficient Segmentation
                  of Ultra-High Resolution Images},
  booktitle    = {{IEEE} Conference on Computer Vision and Pattern Recognition, {CVPR}
                  2019, Long Beach, CA, USA, June 16-20, 2019},
  pages        = {8924--8933},
  publisher    = {Computer Vision Foundation / {IEEE}},
  year         = {2019},

}

@inproceedings{li2021locality,
  author       = {Qi Li and
                  Weixiang Yang and
                  Wenxi Liu and
                  Yuanlong Yu and
                  Shengfeng He},
  title        = {From Contexts to Locality: Ultra-high Resolution Image Segmentation
                  via Locality-aware Contextual Correlation},
  booktitle    = {2021 {IEEE/CVF} International Conference on Computer Vision, {ICCV}
                  2021, Montreal, QC, Canada, October 10-17, 2021},
  pages        = {7232--7241},
  publisher    = {{IEEE}},
  year         = {2021},
}

@InProceedings{wang2018nonlocal,
author = {Wang, Xiaolong and Girshick, Ross and Gupta, Abhinav and He, Kaiming},
title = {Non-Local Neural Networks},
booktitle = {Proceedings of the IEEE Conference on Computer Vision and Pattern Recognition (CVPR)},
month = {June},
year = {2018}
}

@inproceedings{du2023ceasc,
  author       = {Bowei Du and
                  Yecheng Huang and
                  Jiaxin Chen and
                  Di Huang},
  title        = {Adaptive Sparse Convolutional Networks with Global Context Enhancement
                  for Faster Object Detection on Drone Images},
  booktitle    = {{IEEE/CVF} Conference on Computer Vision and Pattern Recognition,
                  {CVPR} 2023, Vancouver, BC, Canada, June 17-24, 2023},
  pages        = {13435--13444},
  publisher    = {{IEEE}},
  year         = {2023},
}

@inproceedings{zhang2023spdet,
  author       = {Zhibin Zhang and
                  Wanli Xue and
                  Kaihua Zhang and
                  Shengyong Chen},
  title        = {'Skimming-Perusal' Detection: {A} Simple Object Detection Baseline
                  in GigaPixel-level Images},
  booktitle    = {{IEEE} International Conference on Multimedia and Expo, {ICME} 2023,
                  Brisbane, Australia, July 10-14, 2023},
  pages        = {2471--2476},
  publisher    = {{IEEE}},
  year         = {2023},
}

@article{chen2022gigadet,
  author       = {Kai Chen and
                  Zerun Wang and
                  Xueyang Wang and
                  Dahan Gong and
                  Longlong Yu and
                  Yuchen Guo and
                  Guiguang Ding},
  title        = {Towards real-time object detection in GigaPixel-level video},
  journal      = {Neurocomputing},
  volume       = {477},
  pages        = {14--24},
  year         = {2022},
}

@article{wang2019deepfusion,
  author    = {Eric Ke Wang and
               Yueping Li and
               Zhe Nie and
               Juntao Yu and
               Zuodong Liang and
               Xun Zhang and
               Siu Ming Yiu},
  title     = {Deep Fusion Feature Based Object Detection
               Method for High Resolution Optical
               Remote Sensing Images},
  journal   = {Applied Sciences},
  volume    = {9},
  number    = {6},
  pages     = {1130},
  year      = {2019},
  publisher = {{MDPI}},
  doi       = {10.3390/app9061130}
}

@article{burt1983laplacian,
  author    = {Burt, Peter J. and Adelson, Edward H.},
  title     = {The {Laplacian} Pyramid as a Compact Image Code},
  journal   = {IEEE Transactions on Communications},
  volume    = {31},
  number    = {4},
  pages     = {532--540},
  year      = {1983},
  doi       = {10.1109/TCOM.1983.1095851}
}

@inproceedings{cai2018cascade,
  author    = {Cai, Zhaowei and Vasconcelos, Nuno},
  title     = {{Cascade R-CNN}: Delving Into High Quality
               Object Detection},
  booktitle = {Proceedings of the IEEE Conference on
               Computer Vision and Pattern Recognition},
  pages     = {6154--6162},
  year      = {2018},
  doi       = {10.1109/CVPR.2018.00644}
}

@inproceedings{shi2025hsfpn,
  author    = {Shi, Zican and Hu, Jing and Ren, Jie and
               Ye, Hengkang and Yuan, Xuyang and Ouyang, Yan
               and He, Jia and Ji, Bo and Guo, Junyu},
  title     = {{HS-FPN}: High Frequency and Spatial Perception
               {FPN} for Tiny Object Detection},
  booktitle = {Proceedings of the Thirty-Ninth {AAAI}
               Conference on Artificial Intelligence},
  publisher = {AAAI Press},
  pages     = {6896--6904},
  year      = {2025},
  doi       = {10.1609/AAAI.V39I7.32740}
}

@inproceedings{guo2026sfdnet,
  author       = {Yang Guo and
                  Zihan Yang and
                  Feifei Kou and
                  Yulan Hu and
                  Ran Zhang and
                  Siyuan Yao},
  editor       = {Paolo Favaro and
                  Zuzana Kukelova and
                  Atsuto Maki and
                  Anna Rohrbach and
                  Konrad Schindler and
                  Federico Tombari},
  title        = {Adaptive Spectrum-Aware Feature Disentangled Network for Small Object
                  Detection},
  booktitle    = {Computer Vision - {ECCV} 2026 - 19th European Conference, Malm{\"{o}},
                  Sweden, September 8-12, 2026, Proceedings, Part {XIV}},
  series       = {Lecture Notes in Computer Science},
  volume       = {17014},
  pages        = {96--115},
  publisher    = {Springer},
  year         = {2026},
}

@article{zhang2023fenet,
  author       = {Hongyun Zhang and
                  Miao Li and
                  Duoqian Miao and
                  Witold Pedrycz and
                  Zhaoguo Wang and
                  Minghui Jiang},
  title        = {Construction of a feature enhancement network for small object detection},
  journal      = {Pattern Recognit.},
  volume       = {143},
  pages        = {109801},
  year         = {2023},

}

@article{yang2026dcas,
  author       = {Minhu Yang and
                  Hexiang Bai and
                  Jianlong Hu and
                  Deyu Li},
  title        = {A dynamic context-aware aggregation strategy for small object detection},
  journal      = {Pattern Recognit.},
  volume       = {170},
  pages        = {112127},
  year         = {2026},

}

@article{lv2026microdetr,
  author       = {Yanxia Lv and
                  Guangwen Dong and
                  Xin Song},
  title        = {MicroDETR: {DETR} with frequency-spatial aware and cross-scale fusion
                  for tiny object detection},
  journal      = {Pattern Recognit.},
  volume       = {179},
  pages        = {113747},
  year         = {2026},

}

@inproceedings{lin2017fpn,
  author       = {Tsung{-}Yi Lin and
                  Piotr Doll{\'{a}}r and
                  Ross B. Girshick and
                  Kaiming He and
                  Bharath Hariharan and
                  Serge J. Belongie},
  title        = {Feature Pyramid Networks for Object Detection},
  booktitle    = {2017 {IEEE} Conference on Computer Vision and Pattern Recognition,
                  {CVPR} 2017, Honolulu, HI, USA, July 21-26, 2017},
  pages        = {936--944},
  publisher    = {{IEEE} Computer Society},
  year         = {2017},

}

@inproceedings{najibi2019autofocus,
  author       = {Mahyar Najibi and
                  Bharat Singh and
                  Larry Davis},
  title        = {AutoFocus: Efficient Multi-Scale Inference},
  booktitle    = {2019 {IEEE/CVF} International Conference on Computer Vision, {ICCV}
                  2019, Seoul, Korea (South), October 27 - November 2, 2019},
  pages        = {9744--9754},
  publisher    = {{IEEE}},
  year         = {2019},
}

@inproceedings{hu2018relation,
  author       = {Han Hu and
                  Jiayuan Gu and
                  Zheng Zhang and
                  Jifeng Dai and
                  Yichen Wei},
  title        = {Relation Networks for Object Detection},
  booktitle    = {2018 {IEEE} Conference on Computer Vision and Pattern Recognition,
                  {CVPR} 2018, Salt Lake City, UT, USA, June 18-22, 2018},
  pages        = {3588--3597},
  publisher    = {Computer Vision Foundation / {IEEE} Computer Society},
  year         = {2018},
}

@article{tang2026gicfafnet,
  author       = {Yinggan Tang and
                  Ziteng Zhao and
                  Quansheng Xu},
  title        = {GIC-FAFNet: Global-local information coordination and feature alignment
                  fusion network for remote sensing object detection},
  journal      = {Pattern Recognit.},
  volume       = {177},
  pages        = {113292},
  year         = {2026},

}

@article{liang2026bioinspired,
  author       = {Xiaoxu Liang and
                  Chuan Lin and
                  Zhiming Zheng and
                  Xintao Pang},
  title        = {A bio-inspired spatial-frequency synergistic model for small object
                  detection},
  journal      = {Pattern Recognit.},
  volume       = {178},
  pages        = {113464},
  year         = {2026},
}

@article{hu2025fsenet,
  author       = {Heng Hu and
                  Sibao Chen and
                  Zhi{-}Hui You and
                  Jin Tang},
  title        = {FSENet: Feature suppression and enhancement network for tiny object
                  detection},
  journal      = {Pattern Recognit.},
  volume       = {162},
  pages        = {111425},
  year         = {2025},
}

\end{document}